\ifx\XeTeXversion\undefined\pdfoutput=1\fi
\newif\ifpreprint
\preprinttrue
\RequirePackage{fix-cm}
\documentclass{article}

\ifpreprint
  \usepackage[preprint]{icml2027}
\else
  \usepackage{icml2027}
\fi
\ifx\XeTeXversion\undefined\usepackage[utf8]{inputenc}\fi
\usepackage[T1]{fontenc}
\usepackage[expansion=false]{microtype}
\usepackage{hyperref}
\usepackage{url}
\usepackage{booktabs}
\usepackage{amsfonts, amsmath, amssymb, amsthm}
\usepackage{graphicx}
\usepackage{subcaption}
\usepackage{multirow}
\usepackage{xcolor}

\newtheorem{proposition}{Proposition}
\newcommand{\hadasmooth}{HadaSmooth}
\newcommand{\sg}{\operatorname{sg}}
\newcommand{\Cov}{\operatorname{Cov}}
\newcommand{\E}{\mathbb{E}}
\newcommand{\R}{\mathbb{R}}
\newcommand{\rms}{\operatorname{rms}}

\newcommand{\mubar}{\hat{\mu}}
\newcommand{\shareH}{\operatorname{Share}_1^{\text{head}}}
\newcommand{\shareR}{\operatorname{Share}_1^{\text{res}}}
\newcommand{\repoNote}{\ifpreprint We release code, evaluation scripts, and pretrained checkpoints at \url{https://github.com/BellXP/IncoherentFeedback}.\else Code is provided in the supplementary material.\fi}

\allowdisplaybreaks[2]
\renewcommand{\dbltopfraction}{0.88}
\renewcommand{\dblfloatpagefraction}{0.80}
\makeatletter
\renewcommand\section{\@startsection{section}{1}{\z@}{-0.064in}{0.008in}{\large\bf\raggedright}}
\renewcommand\subsection{\@startsection{subsection}{2}{\z@}{-0.050in}{0.004in}{\normalsize\bf\raggedright}}
\renewcommand\subsubsection{\@startsection{subsubsection}{3}{\z@}{-0.042in}{0.004in}{\normalsize\sc\raggedright}}
\makeatother
\AtBeginDocument{%
  \setlength{\parskip}{1.10pt plus 0pt minus 0.2pt}%
  \setlength{\abovedisplayskip}{2.0pt plus 0.5pt minus 0.5pt}%
  \setlength{\belowdisplayskip}{2.0pt plus 0.5pt minus 0.5pt}%
  \setlength{\jot}{1.6pt}%
}

\icmltitlerunning{Incoherent Feedback: Eliminating Massive Activations at Softmax Boundaries}

\begin{document}

\twocolumn[
\icmltitle{Incoherent Feedback: Eliminating Massive Activations\texorpdfstring{\\}{ }at Softmax Boundaries}

\begin{icmlauthorlist}
\icmlauthor{Peng Xu}{hfm}
\icmlauthor{Jiacheng Sun}{hfm}
\end{icmlauthorlist}

\icmlaffiliation{hfm}{Huawei Foundation Model Department}
\icmlcorrespondingauthor{Jiacheng Sun}{sunjiacheng1@huawei.com}

\icmlkeywords{massive activations, softmax boundary, LM head, Mixture-of-Experts, Hadamard transform, Muon, AdamW, quantization}

\vskip 0.3in
]
\printAffiliationsAndNotice{}

\begin{abstract}
Muon preserves rotational symmetry across Transformer trunk weights, yet deep residual layers still concentrate activation energy onto one coordinate.
Tracing this concentration reveals a boundary mismatch: per-token normalization leaves a nonzero cross-token mean entering the language-model head on AdamW.
Calibrating skewed token frequencies under softmax loss drives a rank-1 common-mode gradient along this shared mean.
Coordinate-wise AdamW concentrates this gradient onto single axes faster than biases absorb and feeds spikes into deep layers.
Because vocabulary calibration relies on this shared mean, zeroing it degrades language modeling.
We instead introduce \textbf{\hadasmooth{}}, a fixed Hadamard rotation before the output head extending symmetrically to tied embeddings that scatters return gradients uniformly and folds offline into weights.
Up to 9B Mixture-of-Experts pretraining, \hadasmooth{} cuts late-layer channel concentration by $54\times$ and lifts low-bit quantized accuracy by up to $8.5$~pp at zero inference cost.
Pointwise shift invariance further explains why unrotated causal keys self-cancel common-mode gradients unlike attention queries, rotary keys, or Sigmoid routers, and yields foldable centering that eliminates Softmax Mixture-of-Experts dead experts.
\repoNote{}
\end{abstract}

\section{Introduction}
\label{sec:intro}

Deep layers of pretrained Transformer language models routinely develop \emph{massive activations}, where one coordinate exceeds all others across nearly every token \citep{guo2024activedormant,macocco2025outlierheuristic,park2025osp,chen2026gradientsinks,mcclendon2026lifecycle}.
These spikes widen dynamic range and degrade integer post-training quantization (PTQ).
Muon \citep{jordan2024muon,liu2025moonlight} suppresses trunk coordinate outliers \citep{park2025osp}, yet linear projections before softmax gates remain on AdamW and read nonzero-mean activations $\mu = \E_t[h_t]$.
In a 9B Mixture-of-Experts (MoE) model using Muon throughout the trunk, layers 17--24 still collapse onto one channel absorbing half of the final RMSNorm input energy.

Tracing these massive activations to the language-model (LM) head reveals a common-mode feedback loop.
Per-token RMSNorm and LayerNorm leave a nonzero cross-token mean $\mu = \E_t[h_t] \neq \mathbf{0}$ entering the LM head on AdamW.
For any linear projection $z_t = W h_t + b$ with logit gradient $\delta_t = \partial L_t / \partial z_t$ (mean $\bar\delta = \E_t[\delta_t]$), the weight gradient splits into a rank-1 common-mode $G_{\text{cm}} = \bar\delta\,\mu^\top$ and covariance $G_{\text{cov}} = \Cov_t(\delta_t, h_t)$.
Calibrating skewed token frequencies under softmax cross-entropy (CE) keeps $\bar\delta$ nonzero, while coordinate-wise AdamW concentrates it onto single axes faster than scalar biases absorb ($\|\mu\|_1 : 1$).
Together with RMSNorm gain $\gamma$, shared head and residual coordinates send aligned return gradients into late layers.
Frozen-Head controls confirm that a trained LM head alone rebuilds this exact coordinate atop a random trunk, whereas a random head stays flat.

\begin{figure*}[t]
    \centering
    \includegraphics[width=\textwidth]{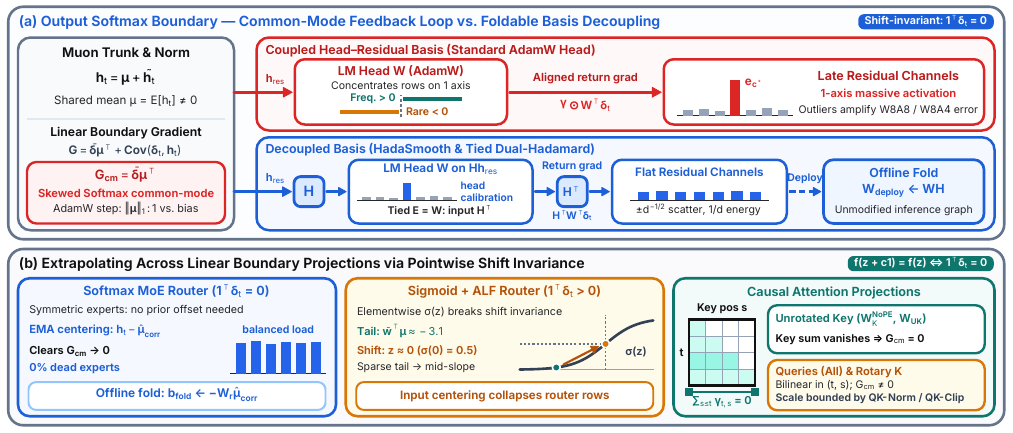}
    \caption{\textbf{Pre-softmax common-mode gradients drive LM-head massive activations and govern boundary decoupling.}
    (a)~A Muon trunk feeds $h_t = \mu + \tilde h_t$ into the LM head. Rank-1 $G_{\text{cm}} = \bar\delta\,\mu^\top$ updates outpace biases by $\|\mu\|_1 : 1$ and align late-layer return gradients. \hadasmooth{} rotates head coordinates via $H$, scatters gradients via $H^\top$, extends to tied weights, and folds into $W_{\text{deploy}} \leftarrow WH$.
    (b)~By pointwise shift invariance, exponential moving average (EMA) centering clears $G_{\text{cm}}$ and folds into $b_{\text{fold}} \leftarrow -W_r\hat\mu_{\text{corr}}$ on Softmax MoE routers. It collapses auxiliary-loss-free (ALF) Sigmoid routers; unrotated causal keys self-cancel, unlike queries and rotary keys.}
    \label{fig:schematic}
\end{figure*}

Because vocabulary calibration relies on $W\mu$, zeroing $G_{\text{cm}}$ at the LM head degrades language modeling and quantization.
We instead introduce \textbf{\hadasmooth{}}, a fixed Hadamard rotation before the LM head extended to tied embeddings via \textbf{Dual-Hadamard} \citep{press2017tying}.
It scatters return gradients uniformly across residual coordinates during training and folds offline into deployed weights at zero inference cost.
Compared with trunk orthogonalization \citep{park2025osp} and gradient sinks \citep{chen2026gradientsinks}, \hadasmooth{} preserves standard optimizers and losses; unlike post-hoc rotations \citep{ashkboos2024quarot,liu2025spinquant}, it adds zero runtime operators.
On 9B MoE pretraining, folded \hadasmooth{} cuts top-1 energy in deep layers by $54\times$, lifts low-bit quantized accuracy across eight tasks by up to $8.5$~pp at zero runtime cost, and compounds with post-training activation quantization.

As summarized in Figure~\ref{fig:schematic}, extrapolating via pointwise shift invariance organizes other pre-softmax and gating boundaries.
In causal attention, triangular sums self-cancel $G_{\text{cm}}$ on unrotated No-Position-Encoding (NoPE) keys, whereas queries and Rotary Position Embedding (RoPE) keys keep nonzero $G_{\text{cm}}$ with no static bias fold.
On those paths, QK-Norm \citep{dehghani2023vit22b,wortsman2024proxies} and QK-Clip \citep{kimi2025k2} bound score growth without removing $G_{\text{cm}}$.
In MoE routing, shift invariance yields foldable exponential moving average (EMA) centering that eliminates dead experts on Softmax routers and predicts auxiliary-loss-free Sigmoid (Sigmoid+ALF; \citealp{wang2024auxiliarylossfree,deepseek2024v3}) collapse.

Our contributions are threefold:
\vspace{-6pt}
\begin{itemize}
\setlength{\itemsep}{0.6pt}\setlength{\parskip}{0pt}\setlength{\parsep}{0pt}
    \item \textbf{Pre-softmax common-mode mechanism of massive activations (\S\ref{sec:row_grad_identity}, \S\ref{sec:phenomenon}, \S\ref{sec:results_controls}).} We derive the common-mode gradient identity and AdamW step asymmetry, and isolate head sufficiency, priors, and RMSNorm gain across Frozen-Head and dense controls.
    \item \textbf{Zero-overhead massive-activation elimination and low-bit deployment (\S\ref{sec:hadasmooth_def}, \S\ref{sec:results_9b}, \S\ref{sec:results_ptq}).} We introduce \hadasmooth{} and Dual-Hadamard, which fold into deployed weights to eliminate late-layer spikes and preserve quantized accuracy on 9B MoE pretraining.
    \item \textbf{Extrapolation across Softmax and gating boundaries (\S\ref{sec:regimes_trunk}, \S\ref{sec:router_method}, \S\ref{sec:results_3b}).} Pointwise shift invariance proves that unrotated causal keys cancel the shared gradient, yields foldable EMA centering for Softmax MoE routers, and predicts Sigmoid+ALF collapse.
\end{itemize}

\section{Common-Mode Gradients and Shift Invariance}
\label{sec:analysis}

We analyze any linear projection $z_t = W h_t + b$ with $W \in \R^{M \times d}$ and optional bias $b \in \R^M$, reading $h_t \in \R^d$ with mean $\mu = \E_t[h_t]$ and logit gradient $\delta_t = \partial L_t / \partial z_t$ of mean $\bar\delta = \E_t[\delta_t]$.
In pre-RMSNorm and LayerNorm Transformers, $h_t$ is already normalized per token, yet $\mu \neq \mathbf{0}$ because RMSNorm skips centering and LayerNorm centers only within each token vector.
On a finite batch $\mathcal{B}$, write $\mubar$, $\hat\delta^{(\mathcal{B})}$, and $u = \mubar/\|\mubar\|_2$.

\subsection{Common-Mode Row-Gradient Identity}
\label{sec:row_grad_identity}

\begin{proposition}[Common-Mode Gradient Identity and Step-Size Asymmetry]
\label{prop:common_mode}
Let $z_t = W h_t + b \in \R^M$ be a linear boundary projection over tokens $t$ with $\mu = \E_t[h_t]$, $\tilde h_t = h_t - \mu$, and $\bar\delta = \E_t[\delta_t]$. Then:
\vspace{-4pt}
\begin{enumerate}
\setlength{\itemsep}{1pt}\setlength{\parskip}{0pt}\setlength{\parsep}{0pt}
    \item[\emph{(i)}] \textbf{Exact decomposition:} Both in population and on every finite batch $\mathcal{B}$, with or without $b$,
    \begin{equation}
    \begin{aligned}
        G &:= \E_t[\delta_t h_t^\top] = \underbrace{\bar\delta\,\mu^\top}_{G_{\text{cm}}} + \underbrace{\Cov_t(\delta_t,\, h_t)}_{G_{\text{cov}}}, \\
        \bar g &:= \E_t[\partial L_t / \partial h_t] = W^\top \bar\delta,
        \qquad
        \nabla_b L = \bar\delta.
    \end{aligned}
    \label{eq:row_grad}
    \end{equation}
    For any $Q \in O(d)$, $\|Q\mu\|_2 = \|\mu\|_2$ and $\|G_{\text{cm}} Q^\top\|_F = \|G_{\text{cm}}\|_F$.
    \item[\emph{(ii)}] \textbf{Prior persistence:} For vocabulary size $M{=}V$, target frequencies $f \in \Delta^{V-1}$, prior $\pi \in \Delta^{V-1}$, $p_t(a) = \operatorname{softmax}(a + \tilde c_t + \log\pi)$ with $a_k = w_k^\top\mu$, $\tilde c_t = W\tilde h_t$, and $Z_t(\mathbf{0}) = \sum_k \pi_k e^{\tilde c_{t,k}}$, even at $\pi = f$, setting $a \equiv \mathbf{0}$ fails $\E_t[p_{t,j}] = f_j$ when $\E_t[Z_t(\mathbf{0})^{-1} e^{\tilde c_{t,j}}]$ varies or $\pi_j > f_j = 0$. Strict convexity of $\E_t[\log\sum_k \pi_k e^{a_k+\tilde c_{t,k}}] - \sum_j f_j a_j$ on $a \perp \mathbf{1}$ gives a unique nonzero $a^*$ for $f > \mathbf{0}$ ($a_j \to -\infty$ when $\pi_j > f_j = 0$); finite batches also keep $\hat\delta^{(\mathcal{B})} \neq \mathbf{0}$ at $b = \log\pi$.
    \item[\emph{(iii)}] \textbf{AdamW step-size asymmetry:} Under $G = G_{\text{cm}}$ and $\nabla_b L = \bar\delta$ from zero weights and moments as $\varepsilon \to 0^+$ with zero intercept decay, Adam moves $\Delta w_j = -\eta \operatorname{sign}(\bar\delta_j)\operatorname{sign}(\mu)$ and $\Delta b_j = -\eta \operatorname{sign}(\bar\delta_j)$ ($\bar\delta_j \neq 0$). Their logit shifts obey
    \begin{equation}
    \begin{aligned}
        |\Delta(w_j^\top \mu)| = \eta \|\mu\|_1
        \quad \text{vs.} \quad
        |\Delta b_j| = \eta,
    \end{aligned}
    \label{eq:adamw_race}
    \end{equation}
    an exact $\|\mu\|_1 : 1$ ratio scaling as $\Theta(\sqrt{d})\|\mu\|_2$ for dense $\mu$.
\end{enumerate}
\end{proposition}

Proofs appear in Appendix~\ref{app:proofs}.
Because $\langle G_{\text{cm}}, G_{\text{cov}} \rangle_F$ need not vanish, we measure dominance via $\|G_{\text{cm}}\|_F^2 / \|G\|_F^2$ and $r_{\sigma_1}(G) = \sigma_1^2(G) / \|G\|_F^2$.
Part~(i) shows orthogonal input rotations preserve $\|\mu\|_2$, leaving router $G_{\text{cm}}$ intact.
Parts~(ii)--(iii) show why priors \citep{menon2021longtail} and biases leave spikes or skew: scalar biases need $\Omega(\Delta b/\eta) > 10^4$ steps across Zipfian priors.
At the LM head, this $\|\mu\|_1 : 1$ asymmetry locks rare-token projections $w_j^\top \mu$ before biases calibrate $\log\pi$; at Softmax routers, it skews load without altering loss.

\subsection{The LM-Head Feedback Loop}
\label{sec:phenomenon}

At the LM head ($M{=}V$), where $\delta_{t,j} = p_{t,j} - \mathbf{1}[y_t = j]$, Eq.~\eqref{eq:row_grad} drives late-layer spikes despite rotational symmetry across Muon trunk weights.
Shared updates keep per-token norms tight while building a cross-token offset measured by mean-vector energy fraction,
\begin{equation}
    \mathrm{MVF} = \frac{\|\E_t[x_t]\|_2^2}{\E_t[\|x_t\|_2^2]},
    \label{eq:mvf}
\end{equation}
with coordinate concentration $\mu_1 := \max_c \mu_c^2 / \|\mu\|_2^2$ at $c^* = \arg\max_c \mu_c^2$.
Three physical stages convert $G_{\text{cm}} = \bar\delta\,\mu^\top$ into one dominant residual coordinate.

\noindent\textbf{Weak covariance damping along $u$.}\enspace
We measure opposing sensitivity along a unit direction $\xi \in \R^d$ by normalized covariance damping, $\|\Cov_t(p_t, h_t^\top \xi)\|_2 / \rms(h_t^\top \xi)$.
Along orthogonal directions $v \perp u$ with $u = \mu / \|\mu\|_2$, $h_t^\top v$ has zero mean, so root-mean-square magnitude equals standard deviation and $G_{\text{cov}}$ opposes drift.
Along $u$, $\rms(h_t^\top u) = (\|\mu\|_2^2 + \operatorname{Var}_t(h_t^\top u))^{1/2}$ is dominated by $\|\mu\|_2$; low relative variance along $u$ weakens covariance damping per unit energy so $G_{\text{cm}}$ dominates $G_{\text{cov}}$.

\noindent\textbf{Coordinate symmetry breaking and RMSNorm gain $\gamma$.}\enspace
Coordinate-wise AdamW breaks $O(d)$ symmetry and drives rare rows toward $\varepsilon$, forcing large amplitudes for negative logits.
Trainable final RMSNorm gain $\gamma$ amplifies spikes twice: suppressing $\gamma_{c^*}$ inflates the pre-norm spike, while median $\gamma > 1$ boosts input energy.

\noindent\textbf{Head--residual coordinate alignment.}\enspace
Because the final RMSNorm is diagonal, the LM head and residual stream share one coordinate basis.
Once head rows concentrate onto an axis, return gradients $W^\top \delta_t$ inject coherent updates along that axis into late layers.
Even when Muon keeps trunk updates isotropic, aligned return gradients rebuild that dominant coordinate across late residual layers.
Disrupting any stage weakens the spike, yet only basis decoupling preserves vocabulary calibration under standard AdamW (Appendix Table~\ref{tab:three_link}).

\subsection{Extrapolating Across Softmax and Gating Boundaries}
\label{sec:regimes_trunk}

We characterize how pointwise shift invariance governs $G_{\text{cm}}$ across pre-softmax and gating boundaries.

\begin{table*}[t]
\centering
\caption{\textbf{Common-mode gradient behavior across linear boundary projections reading nonzero-mean activations $\mu = \E_t[h_t] \neq \mathbf{0}$.}
Pointwise shift invariance and downstream mean-offset demand determine whether the common-mode gradient $G_{\text{cm}} = \bar\delta\,\mu^\top$ self-cancels, admits zero-overhead offline folding via basis rotation or input mean centering, or remains bilinearly coupled across token pairs.}
\label{tab:unified_termA}
\fontsize{7.5}{8.5}\selectfont
\setlength{\tabcolsep}{2.2pt}
\begin{tabular*}{\textwidth}{@{\extracolsep{\fill}}lllll@{}}
\toprule
Boundary Projection & Mean Logit Shift & Gradient Cancellation & Mean-Offset Demand & Zero-Overhead Foldable Decoupling \\
\midrule
Vocabulary Head & Shared class vector & No; $G_{\text{cm}} \neq \mathbf{0}$ & Required; skewed priors & \textbf{Basis rotation}: \hadasmooth{}, Dual-Hadamard \\
Softmax Router & Shared expert vector & No; $G_{\text{cm}} \neq \mathbf{0}$ & Unneeded; symmetric & \textbf{Input centering}: dynamic-warmup EMA \\
Sigmoid+ALF Router & Shared shift on $\sigma$ & No; $G_{\text{cm}} \neq \mathbf{0}$ & Required; $\bar w^\top\mu < 0$ & \textbf{Not applicable}; centering collapses rows \\
\midrule
Attention: Unrotated Key & Uniform across $s \le t$ & \textbf{Exact}; $G_{\text{cm}} \equiv \mathbf{0}$ & Cancels in Softmax & \textbf{None needed}; self-canceling \\
Attention: Queries (All) \& Rotary Keys & Bilinear in $(t, s)$ & No; $G_{\text{cm}} \neq \mathbf{0}$ & Bilinear in $(t, s)$ & \textbf{No static bias fold}; QK-Norm / QK-Clip \\
\bottomrule
\end{tabular*}
\end{table*}

\begin{proposition}[Pointwise Shift-Invariance Criterion]
\label{prop:shift_invariance}
Let $f : U \to \R^K$ be differentiable on an open shift-invariant domain $U \subseteq \R^M$, applied to $z_t = W h_t$ with $\delta_t = \partial \mathcal{L}(f(z_t), y_t) / \partial z_t$. Then:
\vspace{-4pt}
\begin{enumerate}
\setlength{\itemsep}{1pt}\setlength{\parskip}{0pt}\setlength{\parsep}{0pt}
    \item[\emph{(i)}] \textbf{Criterion:} $f(z + c\mathbf{1}_M) = f(z)$ for all $z \in U$ and $c \in \R$ iff $(Df(z))\mathbf{1}_M \equiv \mathbf{0}$, i.e., $\mathbf{1}_M^\top \delta_t \equiv 0$ for all smooth $\mathcal{L}$. Thus $\mathbf{1}_M^\top G = \mathbf{1}_M^\top G_{\text{cm}} = \mathbf{0}^\top$, and the across-row mean $\bar w^\top \mu$ ($\bar w = \frac{1}{M}W^\top\mathbf{1}_M$) drops out of Softmax outputs. Centering $z_t' = W(h_t - \mu)$ clears $G_{\text{cm}}$ by zeroing $\E_t[z_t'] = \mathbf{0}$, including all $M{-}1$ differential offsets $(w_i - \bar w)^\top\mu$. It suits balanced Softmax routers and folds into a static bias, whereas Zipfian LM heads keep $(w_i - \bar w)^\top\mu \neq 0$ and use basis rotation.
    \item[\emph{(ii)}] \textbf{Shift-invariant cases:} Full Softmax heads and Top-$K$ Softmax routers obey $\mathbf{1}^\top \delta_t \equiv 0$ away from selection ties, with or without Switch auxiliary loss. In causal attention with scores $z_{t,s} = d_h^{-1/2} q_t^\top k_s$, gradients $\gamma_{t,s} = \partial L/\partial z_{t,s}$, and unrotated linear keys $k_s = W_K^{\text{NoPE}} h_s$, per-query invariance $\sum_{s=1}^t \gamma_{t,s} \equiv 0$ exchanges across the causal triangle:
    \begin{equation}
    \begin{aligned}
        \sum_{s=1}^T \frac{\partial L}{\partial k_s}
        &= d_h^{-1/2}\sum_{t=1}^T q_t \!\left(\sum_{s=1}^t \gamma_{t,s}\right) \equiv \mathbf{0} \\
        &\implies G_{\text{cm}}(W_K^{\text{NoPE}}) \equiv \mathbf{0},
    \end{aligned}
    \label{eq:attn_key_zero}
    \end{equation}
    covering $W_K^{\text{NoPE}}$ and Multi-head Latent Attention (MLA) \citep{deepseek2024v2} unrotated key weights $W_{UK}$. RoPE \citep{su2024roformer} rotates $k_s = R_s W_K^{\text{RoPE}} h_s$, leaving $\sum_{s=1}^t \gamma_{t,s} R_s^\top \neq \mathbf{0}$ on $W_K^{\text{RoPE}}$ and $W_{KR}$; all queries ($W_Q, W_{UQ}$) couple with position-varying $k_s$ and keep $G_{\text{cm}} \neq \mathbf{0}$ even without RoPE.
    \item[\emph{(iii)}] \textbf{Sigmoid+ALF router:} For Top-$K$ set $\mathcal{T}_t \subseteq \{1,\dots,E\}$ and $\gamma_{\text{scale}} > 0$, put $s_{t,e} = \sigma(z_{t,e})$, $S_t = \sum_{j\in\mathcal{T}_t} s_{t,j}$, and $g_{t,e} = \gamma_{\text{scale}}\, s_{t,e} / S_t$. ALF adds its dynamic bias post-sigmoid for selection only. Uncentered sparse routing operates at negative mean logit $\bar w^\top \mu < 0$ in the sparse tail $\sigma(z)\approx e^z$. Away from ties, degree-$0$ Euler homogeneity gives $\sum_{e\in\mathcal{T}_t} s_{t,e} (\partial L_{\text{main},t}/\partial s_{t,e}) = 0$; $\sigma'(z) = s(1-s)$ yields
    \begin{equation}
    \begin{aligned}
        \mathbf{1}_E^\top \delta_t^{\text{main}}
        &= \sum_{e\in\mathcal{T}_t} s_{t,e}(1 - s_{t,e})\frac{\partial L_{\text{main},t}}{\partial s_{t,e}} \\
        &= -\sum_{e\in\mathcal{T}_t} s_{t,e}^2 \frac{\partial L_{\text{main},t}}{\partial s_{t,e}} > 0
    \end{aligned}
    \label{eq:sigmoid_alf_cm}
    \end{equation}
    whenever higher-scoring selected experts reduce loss vs.\ the Top-$K$ mean. Without a pre-sigmoid offset, centering $z_t = W_r(h_t - \tilde\mu)$ with a running mean $\tilde\mu \approx \mu$ pins $\E_t[z_t] \approx \mathbf{0}$ near $\sigma(0){=}0.5$, leaving $\mathbf{1}_E^\top \bar\delta^{\text{main}} > 0$ unopposed to collapse rows along $-\mu$.
\end{enumerate}
\end{proposition}

Table~\ref{tab:unified_termA} synthesizes Proposition~\ref{prop:shift_invariance} across vocabulary, routing, and causal attention boundaries.
Unrotated causal keys self-cancel $G_{\text{cm}}$ identically, whereas all queries ($W_Q, W_{UQ}$) and rotary keys ($W_K^{\text{RoPE}}, W_{KR}$) retain nonzero $G_{\text{cm}}$.
Query gradients couple with position-varying keys $k_s$ even without RoPE, and centering creates bilinear terms ($-d_h^{-1/2} q_t^\top R_s W_K \tilde\mu$ or $-d_h^{-1/2} (W_Q \tilde\mu)^\top k_s$) with no static bias fold.
Muon prevents coordinate alignment on $W_Q$ and $W_K$ yet leaves bilinear score scale $q_t^\top k_s / \sqrt{d_h}$ unbounded, requiring QK-Norm \citep{dehghani2023vit22b,wortsman2024proxies} or QK-Clip \citep{kimi2025k2}.
Routing tests appear in \S\ref{sec:results_3b}, and FP64 attention probes appear in Appendix Table~\ref{tab:app_attn_termA}.

\section{Offline-Foldable Boundary Decoupling}
\label{sec:method}

We eliminate massive activations at the LM head via basis rotation and extrapolate decoupling to Softmax MoE routers via input centering.
Both fixed transforms fold offline into deployed weights and biases.

\subsection{Eliminating Massive Activations: \hadasmooth{} and Dual-Hadamard}
\label{sec:hadasmooth_def}\label{sec:incoherent_bwd}

Removing $G_{\text{cm}}$ directly harms calibration and quantization.
As a diagnostic control, we define \textbf{Stop-Grad Mean} by replacing the LM-head logits with
\begin{equation}
    z_t = W\bigl(h_t - \sg(\mubar)\bigr) + \sg(W\mubar),
    \label{eq:stopgrad_mean}
\end{equation}
where $\sg(\cdot)$ stops gradients; this preserves exact forward logits and trunk gradients $\partial L/\partial h_t$ while stripping $G_{\text{cm}}$ from $\nabla_W L$.
Altering head AdamW via row-pooled moments instead changes head optimization.
We instead break head--residual basis alignment by inserting a fixed normalized Hadamard matrix $H \in O(d)$ satisfying $H^\top H = H H^\top = I_d$ and $|H_{ij}| = d^{-1/2}$ between the final RMSNorm output $h_{\text{res}} \in \R^d$ and the LM-head weight $W \in \R^{V \times d}$:
\begin{equation}
    h_{\text{head}} = H h_{\text{res}},\;
    z = W H h_{\text{res}},\;
    \tfrac{\partial L}{\partial h_{\text{res}}} = H^\top W^\top \delta.
    \label{eq:hadasmooth_fwd}
\end{equation}
Common-mode gradients and AdamW optimization stay intact in head coordinates $h_{\text{head}}$.
Meanwhile, $H^\top$ scatters return gradients uniformly across all $d$ residual axes with magnitude $d^{-1/2}$, or $0.00078$ energy share at $d=1{,}280$, so norms and gates see no spike and Muon updates remain invariant.

\noindent\textbf{Kronecker construction.}\enspace
Normalized Hadamards hit minimal coherence $\max_{i,j}|H_{ij}| = d^{-1/2}$ \citep{chee2023quip,tseng2024quipsharp}, whereas Haar-random $Q \in O(d)$ reaches $\max_i |Q_{i,k^*}| \approx \sqrt{2\ln(d)/d}$, carrying roughly $14\times$ higher peak energy share at $d=1{,}280$.
Factoring $H_d = H_m \otimes H_{2^k}$ yields Sylvester--Walsh $H_{1024} = H_2^{\otimes 10}$ at power-of-two widths alongside Paley-I $\times$ Sylvester constructions \citep{paley1933orthogonal} such as $H_{1280} = H_{20}\otimes H_{64}$ and $H_{768} = H_{12}\otimes H_{64}$ at composite dimensions, admitting structured transforms at negligible training cost.

\noindent\textbf{Symmetric Dual-Hadamard tying.}\enspace
\label{sec:method_deploy}
When input and output embeddings share weights $E = W \in \R^{V \times d}$ \citep{press2017tying}, rotating only the output misaligns token spaces.
Because Paley-I Kronecker factors obey $H^\top H = I_d$ with $H^\top \neq H$, applying $H^\top$ to input lookups before positional embeddings or dropout and $H$ to $h_t$ gives
\begin{equation}
\begin{aligned}
    e_t^{\text{in}} &= H^\top W_{t,:}^\top = (W H)_{t,:}^\top, \\
    z_t &= W (H h_t) = (W H) h_t,
\end{aligned}
    \label{eq:dual_hadamard}
\end{equation}
so both endpoints share one effective matrix $W_{\text{deploy}} = W H$ in residual coordinates while AdamW updates one tied $W$.

\subsection{Extrapolating to Softmax Routers: Dynamic-Warmup EMA}
\label{sec:router_method}

By Proposition~\ref{prop:shift_invariance}, shift-invariant Softmax MoE routers let us remove $G_{\text{cm}}$ directly by subtracting a stop-gradient estimate of the global token mean: $z_t = W_r (h_t - \sg(\hat\mu_{\text{corr}}^{(k)}))$.

\begin{figure*}[t]
    \centering
    \includegraphics[width=\textwidth]{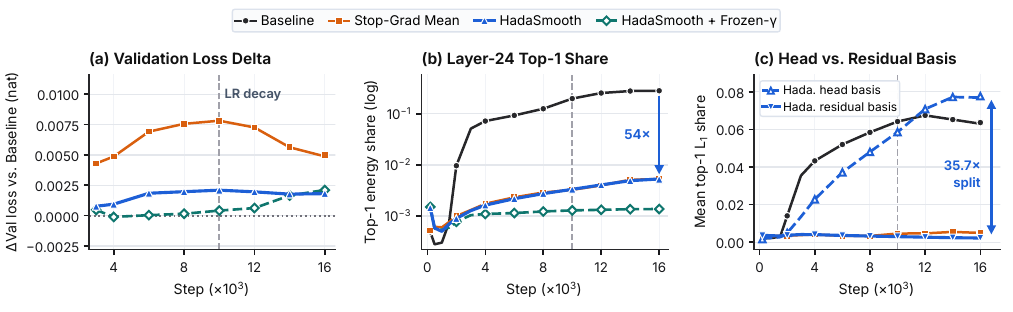}
    \caption{\textbf{\hadasmooth{} removes late-layer spikes at matched loss across 16k 9B steps.}
    (a)~Online Val loss delta vs.\ Baseline, 3k--16k with LR decay dashed: \hadasmooth{} tracks Baseline; Stop-Grad Mean stays $+0.005$~nat worse.
    (b)~Online layer-24 top-1 share (log): $54\times$ drop, or $207\times$ with Frozen-$\gamma$.
    (c)~Head vs.\ residual top-1 $L_1$ gradient share: \hadasmooth{} retains concentration on a single rotated head-basis coordinate (dashed blue) while holding the residual basis at $0.0022$, a $35.7\times$ split; offline endpoints in Table~\ref{tab:main_9b}.}
    \label{fig:overview_16k}
\end{figure*}

At step $k \ge 1$, let $\mu_{\text{batch}}^{(k)}$ denote the global batch token mean. We apply dynamic warmup $\beta_k = \min(0.99, 1 - 1/(k+5))$ and track $P_k = \prod_{j=1}^k \beta_j$ from $P_0 = 1$ and $\hat\mu_{\text{ema}}^{(0)} = \mathbf{0}$:
\begin{equation}
\begin{aligned}
    \hat\mu_{\text{ema}}^{(k)} &= \beta_k \hat\mu_{\text{ema}}^{(k-1)} + (1 - \beta_k)\mu_{\text{batch}}^{(k)}, \\
    \hat\mu_{\text{corr}}^{(k)} &= \frac{\hat\mu_{\text{ema}}^{(k)}}{1 - P_k},
    \qquad
    b_{\text{fold}} := -W_r \hat\mu_{\text{corr}}.
\end{aligned}
    \label{eq:router_ema_fold}
\end{equation}
By induction, the weights on $\mu_{\text{batch}}^{(1)},\dots,\mu_{\text{batch}}^{(k)}$ sum exactly to $1 - P_k$ at every step $k \ge 1$, as proved in Appendix~\ref{app:proofs}.
As predicted by Proposition~\ref{prop:shift_invariance}(iii), Eq.~\eqref{eq:router_ema_fold} is \emph{not} applied to non-invariant Sigmoid+ALF routers, which rely on a negative mean logit $\bar w^\top \mu < 0$.

\noindent\textbf{Exact offline folding.}\enspace
Both linear transforms fold identically into checkpoint parameters after training.
At the LM head and tied embedding, associativity $(X H^\top) W^\top = X (W H)^\top$ and $H^\top W_{t,:}^\top = (W H)_{t,:}^\top$ replaces $W$ offline with $W_{\text{deploy}} \leftarrow W H$.
At Softmax routers, linearity $W_r (h_t - \hat\mu_{\text{corr}}) = W_r h_t + b_{\text{fold}}$ absorbs the centering offset into a static pre-softmax bias $b_{\text{fold}} = -W_r \hat\mu_{\text{corr}}$.
Unlike QuaRot \citep{ashkboos2024quarot} and SpinQuant \citep{liu2025spinquant}, deployed models execute unmodified inference graphs with zero runtime operators.

\section{Eliminating Massive Activations: Controlled Attribution to 9B Deployment}
\label{sec:results}\label{sec:setup}

\begin{figure*}[t]
    \centering
    \includegraphics[width=\textwidth]{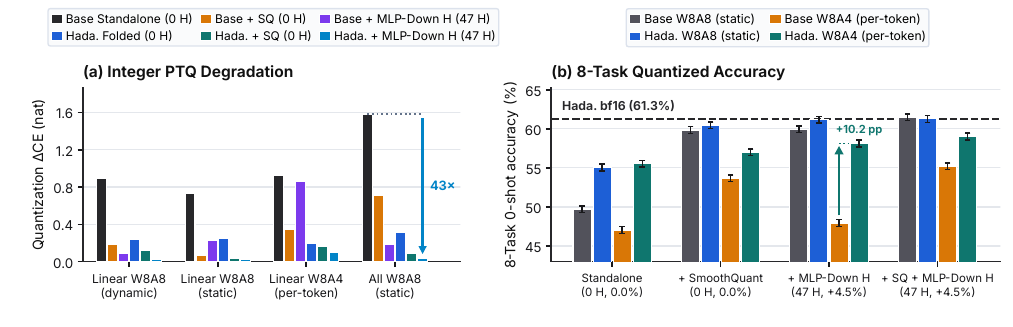}
    \caption{\textbf{Folded \hadasmooth{} compounds with SmoothQuant and MLP-Down Hadamard to cut PTQ error $43\times$ and recover bf16 accuracy.}
    (a)~PTQ $\Delta\text{CE}$ on $65{,}476$ disjoint tokens ($0$ folded vs.\ $47$ online $H$); \hadasmooth{} + MLP-Down $H$ cuts All-W8A8 $43\times$ ($+1.581{\to}{+}0.037$~nat).
    (b)~8-task accuracy with single-GPU INT8 $\Delta$latency ($N{=}16$ decode, 8-task SE $\mathrm{SE}_8{=}\pm 0.43\%$); at $+4.5\%$ W8A4, \hadasmooth{} lifts Baseline $+10.2$~pp ($47.9{\to}58.1\%$), and SmoothQuant (SQ) hits $59.0\%$ ($61.3\%$ W8A8).}
    \label{fig:ptq_16k}
\end{figure*}

\begin{figure*}[t]
    \centering
    \includegraphics[width=\textwidth]{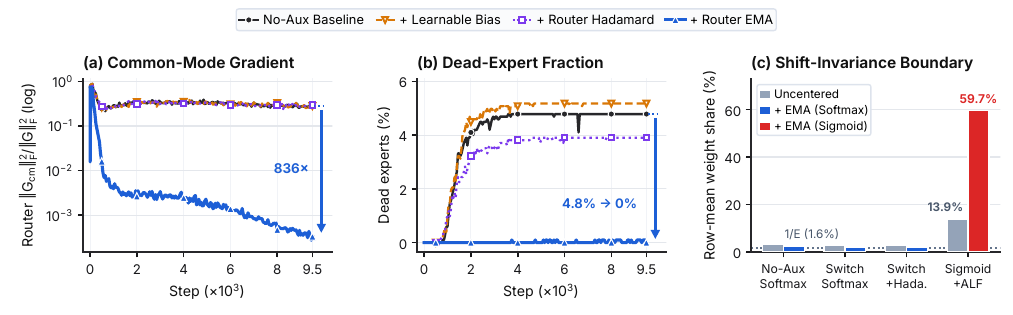}
    \caption{\textbf{EMA centering eliminates dead experts on Softmax routers but collapses Sigmoid+ALF.}
    (a)~No-Aux Softmax $\|G_{\text{cm}}\|_F^2/\|G\|_F^2$ on log scale: EMA cuts it $836\times$ from $0.280$ to $0.00033$.
    (b)~EMA eliminates dead experts.
    (c)~Row-mean share $E\|\bar w\|_2^2/\|W_r\|_F^2$, 16L mean with $1/E = 1.6\%$ dotted: Softmax stays $1.98\%$--$3.25\%$; Sigmoid+ALF jumps from $13.9\%$ to $59.7\%$ and $14.5\%$ to $60.8\%$ with \hadasmooth{}.}
    \label{fig:3b_moe_dichotomy}
\end{figure*}

We first isolate head sufficiency and each feedback mechanism on Frozen-Head, 163M dense, and 110M tied controls, then scale \hadasmooth{} to 9B MoE pretraining and quantized deployment.
Within every scale, arms share identical, non-swept optimizer schedules and published default hyperparameters, detailed in Appendix~\ref{app:details}.

\subsection{Controlled Dense and Tied-Embedding Attribution}
\label{sec:results_controls}\label{sec:frozen_head}

Training two identical random Muon trunks with frozen LM heads and frozen final RMSNorm gains isolates head sufficiency.
The \textbf{Frozen Trained Head} rebuilds the pretrained head's exact dominant coordinate, reaching $0.147$ layer-24 share at step~500 and $0.537$ final RMSNorm share at step~$1{,}000$, whereas the \textbf{Frozen Random Head} stays flat at $0.0025$.

Table~\ref{tab:controls_163m} next isolates priors, biases, head moments, and basis alignment without mixing corpora (Appendix~\ref{app:lr_stress}).
Block~A1 trains 163M GPT-2 on FineWeb \citep{penedo2024fineweb}, Block~A2 tests vocabulary biases on FineWeb-Edu, and Block~B tests Dual-Hadamard (Eq.~\eqref{eq:dual_hadamard}) on 110M tied models ($E=W$, $H_{768}=H_{12}\otimes H_{64}$).

\begin{table}[!b]
\centering
\caption{\textbf{Priors and biases retain late-layer spikes on Muon trunks, whereas \hadasmooth{} and Dual-Hadamard suppress them.} Blocks~A1/A2 train 163M GPT-2 (4k steps) on FineWeb / FineWeb-Edu; Block~B trains tied 110M ($E{=}W$) at $1\times$ (4k) and $4\times$ LR (1.5k). Max/Med is peak-to-median activation ratio (Table~\ref{tab:app_adamw_trunk}; best in \textbf{bold}).}
\label{tab:controls_163m}\label{tab:tied_110m}
\scriptsize
\renewcommand{\arraystretch}{0.95}
\setlength{\tabcolsep}{2.2pt}
\begin{tabular*}{\columnwidth}{@{\extracolsep{\fill}}lccc@{}}
\toprule
Condition & Val CE (nat) $\downarrow$ & Final-Layer $\mu_1$ $\downarrow$ & Max/Med $\downarrow$ \\
\midrule
\multicolumn{4}{@{}l@{}}{\emph{Block~A1: 163M Untied GPT-2 (FineWeb)}} \\
Baseline & 3.731 & 0.281 & 39.5 \\
Fixed Unigram Prior ($z_t+\log f$) & \textbf{3.728} & 0.504 & 53.0 \\
Sink-Free Attention ($k,v$ bias) & 3.729 & 0.310 & 40.0 \\
Stop-Grad Mean & 3.748 & \textbf{0.023} & \textbf{21.5} \\
\texttt{RowAdam} Head & 3.733 & 0.120 & 26.0 \\
\textbf{\hadasmooth{}} & 3.731 & 0.042 & 24.5 \\
\midrule
\multicolumn{4}{@{}l@{}}{\emph{Block~A2: 163M Untied GPT-2 Vocabulary Bias (FineWeb-Edu)}} \\
Baseline & \textbf{3.401} & 0.242 & 32.1 \\
+ Vocabulary Bias, zero-init & 3.405 & \textbf{0.211} & 31.5 \\
+ Vocabulary Bias, $\log f$-init & 3.403 & 0.302 & \textbf{31.3} \\
\midrule
\multicolumn{4}{@{}l@{}}{\emph{Block~B: 110M Tied Pre-RMSNorm ($E=W$, FineWeb-Edu)}} \\
$1\times$ LR Tied Baseline & 2.931 & 0.338 & 37.8 \\
$1\times$ LR \textbf{+ Dual-Hadamard} & \textbf{2.925} & \textbf{0.025} & \textbf{31.9} \\
$4\times$ LR Tied Baseline & \textbf{3.024} & 0.546 & 55.8 \\
$4\times$ LR \textbf{+ Dual-Hadamard} & 3.032 & \textbf{0.021} & \textbf{24.5} \\
\bottomrule
\end{tabular*}
\end{table}

Four patterns stand out in Table~\ref{tab:controls_163m} and Appendix Table~\ref{tab:app_adamw_trunk}.
First, priors and biases do not prevent the single-channel spike.
Zero-init biases lag under the $\|\mu\|_1 : 1$ step asymmetry at $\|b\|_\infty \approx 0.14$, and exact $\log f$ init with $\mathrm{corr}=0.9999$ and $\|b\|_\infty=9.57$ still leaves $\mu_1 = 0.302$ via softmax convexity and finite batches.
A 9B bias run reaches layer~24 share $0.0853$ by step~3.9k, above the $0.0723$ Baseline at 4k.
Uniform-target 163M runs collapse to $\mu_1=0.516$ via finite-batch $\hat\delta^{(\mathcal{B})}$ on AdamW.

Second, row-pooled AdamW via \texttt{RowAdam} \citep{zhang2025adammini} eliminates uniform-target collapse to $\mu_1 = 0.0026$ and halves Muon-trunk $\mu_1$.
On AdamW trunks, \hadasmooth{} cuts final-layer $\mu_1$ by $5.5$--$6.0\times$ while middle layers retain trunk-AdamW outliers \citep{sun2024massive}, and removing attention sinks \citep{xiao2024streamingllm} with key and value biases leaves $\mu_1=0.310$ intact.

Third, across the 12-run learning-rate stress suite in Appendix Table~\ref{tab:app_lr_stress}, \hadasmooth{} cuts $\mu_1$ by $35.0\times$ at $4\times$ LR while improving loss by $0.011$~nat, whereas Stop-Grad Mean hurts loss.
Fourth, Dual-Hadamard cuts tied $\mu_1$ by $13.6\times$ at $1\times$ LR with a $0.0053$~nat gain, folding offline into a single embedding matrix.
At the unannealed $4\times$ LR 1.5k stress point, it cuts $\mu_1$ by $26\times$ within $+0.008$~nat across overlapping seeds before 4k convergence.

\subsection{9B MoE Pretraining and Basis Relocation}
\label{sec:results_9b}\label{sec:results_monitor}

We scale \hadasmooth{} to a 9B 24-layer MoE trained for $16{,}000$ steps, totaling $134.2$B tokens across 32~GPUs.
It uses MLA \citep{deepseek2024v2}, 4-stream hyper-connections \citep{zhu2025hyperconnections}, sandwich RMSNorm \citep{zhang2019rmsnorm}, and SwiGLU \citep{shazeer2020swiglu}.
Layers 2--24 run 128 experts with top-8 Sigmoid+ALF routing on AdamW above a dense first layer, with an untied LM head and no router centering in Appendix~\ref{app:details}.
Five matched arms compare \textbf{Baseline}, \textbf{Baseline + Frozen-$\gamma$}, \textbf{Stop-Grad Mean}, \textbf{\hadasmooth{}}, and \textbf{\hadasmooth{} + Frozen-$\gamma$}, adding $+0.10\%$ step time for \hadasmooth{} vs.\ $+1.44\%$ for Stop-Grad Mean in Appendix Table~\ref{tab:app_int8_latency}.

\begin{table}[!b]
\centering
\caption{\textbf{9B MoE endpoints at 16k steps on offline 64-sequence probes and final validation.}
Final validation lies $0.0034$~nat below periodic passes; offline layer-24 share drops $51\times$ from $0.2876$ to $0.0056$ with peak $74.3$ to $10.2$, matching $54\times$ and $84.8$ to $10.0$ online.
Head rows evaluate 100 median-confidence tokens spanning the 45th--55th percentile of $\max_j z_{t,j}$ on each arm's dominant head coordinate; PR denotes participation ratio. Best in \textbf{bold}.}
\label{tab:main_9b}
\scriptsize
\renewcommand{\arraystretch}{0.94}
\setlength{\tabcolsep}{2.2pt}
\begin{tabular*}{\columnwidth}{@{\extracolsep{\fill}}lccccc@{}}
\toprule
Metric at 16k (9B MoE) & Base & Frozen-$\gamma$ & Stop-Grad & \textbf{Hada.} & Hada.+Frz-$\gamma$ \\
\midrule
Val loss (nat) $\downarrow$ & \textbf{2.0682} & 2.0698 & 2.0731 & 2.0700 & 2.0703 \\
L24 top-1 share $\downarrow$ & 0.2876 & 0.1126 & 0.0053 & 0.0056 & \textbf{0.0017} \\
L24 peak $\max|x|$ $\downarrow$ & 74.3 & 40.0 & 7.3 & 10.2 & \textbf{7.2} \\
L24 $\mathrm{MVF}$ $\downarrow$ & 0.603 & 0.461 & 0.441 & 0.395 & \textbf{0.341} \\
Head med.-conf.\ top-1 (\%) & 22.7 & 11.9 & 0.8 & 31.4 & 0.9 \\
Head PR & 24.9 & 144.7 & 378.7 & 13.7 & 374.9 \\
\bottomrule
\end{tabular*}
\end{table}

At 16k steps, folded weights $W_{\text{deploy}} \leftarrow W H$ match unfused bf16 logits across $4{,}096$ tokens to FP32 Frobenius error $7.6 \times 10^{-7}$ and $\mathrm{KL} \le 9.3 \times 10^{-5}$.
We run 64-sequence probes, simulated PTQ on 16 disjoint validation sequences, and zero-shot evaluation \citep{gao2024lmeval} across LAMBADA \citep{paperno2016lambada}, ARC-C/E \citep{clark2018arc}, HellaSwag \citep{zellers2019hellaswag}, WinoGrande \citep{sakaguchi2020winogrande}, PIQA \citep{bisk2020piqa}, BoolQ \citep{clark2019boolq}, and OpenBookQA \citep{mihaylov2018openbookqa}.

In 9B Baseline, token norms stay tight ($1.3\times$ p99.9-to-median at 10k), whereas layer-24 $\mathrm{MVF}$ reaches $0.56$ at 10k and $0.60$ at 16k.
From layer~17 onward (Appendix Figure~\ref{fig:depth_16k}), that mean collapses onto one residual coordinate carrying $53.5\%$ of final RMSNorm energy at 10k and $48.8\%$ at 16k ($r = 0.90$ token-frequency correlation).

In Figure~\ref{fig:overview_16k} and Table~\ref{tab:main_9b}, \hadasmooth{} eliminates this dominant coordinate through layer~24 at matched loss: online at 16k, top-1 energy drops $54\times$, or $207\times$ with Frozen-$\gamma$, and peak $\max|x|$ falls $8.5\times$ from $84.8$ to $10.0$.

Paired 64-sequence $95\%$ bootstrap confidence intervals (CIs) for \textbf{Frozen-$\gamma$}, \textbf{\hadasmooth{}}, and \textbf{Hada.+Frz-$\gamma$} span zero (Appendix Table~\ref{tab:app_paired_ce}).
Only \textbf{Stop-Grad Mean} hurts loss, adding $+0.0035$~nat paired with a strictly positive CI and $6.8\times$ more zero-frequency token mass.
In Figure~\ref{fig:overview_16k}c, \hadasmooth{} holds the head spike on one rotated axis while $H^\top$ caps residual share at $0.0022$, a $35.7\times$ split, whereas Baseline and Frozen-$\gamma$ stay locked.
Along $u$, low variation with coefficient of variation ($\mathrm{CV}$) $0.25$--$0.34$ weakens covariance damping $2.5$--$4.3\times$ in Appendix Figure~\ref{fig:feedback_16k}b.
Meanwhile, $\gamma$ inflates pre-norm share $2.6\times$ and post-norm energy $2.2\times$ (median $\gamma{=}1.54$); freezing $\gamma \equiv 1$ dissolves the rotated head spike $34\times$ at 16k steps (Appendix~\ref{app:freeze_gamma}, Figure~\ref{fig:appendix_freeze}).

\subsection{Low-Bit Quantization and Hardware Latency}
\label{sec:results_ptq}

Folded \hadasmooth{} protects integer PTQ with zero runtime cost in Figure~\ref{fig:ptq_16k}, Table~\ref{tab:ptq_lmeval}, and Appendix Tables~\ref{tab:app_ptq_full}--\ref{tab:app_ptq_tiers}.
It cuts native PTQ $\Delta\text{CE}$ by $4.2$--$25\times$, or $29.6\times$ with Frozen-$\gamma$, and lifts zero-overhead folded accuracy by $+5.34$~pp on static W8A8 and $+8.50$~pp on both W8A4 and residual INT8.
Stop-Grad Mean trails dynamic W8A8 ($51.73\%$ vs.\ $56.01\%$, Table~\ref{tab:app_lmeval_icml27_41}) because stripping $G_{\text{cm}}$ triggers layer 11--13 MLP down-projection spikes ($|x|{=}824$).
\hadasmooth{} instead removes $2.1\times$ super-additive compounding across MLP down-projections (Appendix~\ref{app:ptq_and_paired}).
FP8 and MXFP8 stay near-lossless within $\Delta\text{CE} < 0.01$~nat across all arms \citep{micikevicius2022fp8,rouhani2023microscaling,fishman2025scalingfp8}.

\begin{table}[!b]
\centering
\caption{\textbf{9B 16k 8-task zero-shot mean (\%) and matched-rotation methods.}
Top: standalone folded evaluation at zero runtime overhead.
Bottom: static W8A8 and per-token W8A4 paired by online $H$, with SQ = SmoothQuant and single-GPU INT8 $\Delta$latency.
Best per row or pair in \textbf{bold}.}
\label{tab:ptq_lmeval}
\scriptsize
\renewcommand{\arraystretch}{0.90}
\setlength{\tabcolsep}{2.2pt}
\begin{tabular*}{\columnwidth}{@{\extracolsep{\fill}}lccc@{}}
\toprule
Precision Mode (Zero Runtime Overhead) & Base & \textbf{Hada.} & \textbf{Hada.+Frz-$\gamma$} \\
\midrule
bf16 (reference) & 61.58 & 61.28 & \textbf{61.89} \\
Residual INT8 (per-tensor) & 51.28 & 59.78 & \textbf{60.73} \\
Linear W8A8 (per-tensor, dynamic)$^\ddagger$ & 53.85 & 56.01 & 55.64 \\
Linear W8A8 (per-tensor, static) & 49.70 & 55.04 & \textbf{55.07} \\
Linear W8A4 (per-token) & 47.04 & 55.54 & \textbf{56.25} \\
\bottomrule
\end{tabular*}\par\vspace{3pt}
\begin{tabular*}{\columnwidth}{@{\extracolsep{\fill}}lcccccc@{}}
\toprule
& & & \multicolumn{2}{c}{W8A8 (static)} & \multicolumn{2}{c}{W8A4 (per-tok)} \\
\cmidrule(lr){4-5}\cmidrule(lr){6-7}
Method & Online $H$ & $\Delta$Lat. & Base & \textbf{Hada.} & Base & \textbf{Hada.} \\
\midrule
Standalone & 0 & 0.0\% & 49.70 & \textbf{55.04} & 47.04 & \textbf{55.54} \\
+ SQ (folded) & 0 & 0.0\% & 59.83 & \textbf{60.45}$^\star$ & 53.68 & \textbf{56.99}$^\star$ \\
+ MLP-Down $H$ & 47 & +4.5\% & 59.96 & \textbf{61.18} & 47.93 & \textbf{58.12} \\
+ SQ + MLP-Down $H$ & 47 & +4.5\% & \textbf{61.48} & 61.28 & 55.20 & \textbf{59.02} \\
\bottomrule
\end{tabular*}
\par\vspace{2pt}
\begin{minipage}{\columnwidth}
\scriptsize $\Delta$Lat.: single-GPU INT8 decode ($N{=}16$, $172.8$~ms folded); $+1.7$--$9.8\%$ for 47 MLP-Down $H$ vs.\ $+7.4$--$53.0\%$ for 215 Full $H$.
$^\ddagger$TransformerEngine (TE): Base/Hada.\ unfused (Table~\ref{tab:app_lmeval_tiers}), Hada.+Frz-$\gamma$ fused (Table~\ref{tab:app_lmeval_full}, $\Delta{\le}0.85$~pp); unbolded.
$^\star$Hada.+Frz-$\gamma$+SQ (0 $H$) hits \textbf{60.56\%} W8A8 and \textbf{57.11\%} W8A4; Base+Full $H$ ($+18.7\%$) hits $59.73\%$ / $59.48\%$.
$\mathrm{SE}_8{=}\pm 0.43$--$0.44\%$; full 41$\times$8 matrix in Appendix~\ref{app:ptq_and_paired}.
\end{minipage}
\end{table}

Full linear coverage needs $215$ online rotations because 4-stream gates and sandwich norms block offline folding even for SpinQuant.
Rotating only SwiGLU MLP down-projection inputs uses $47$ ops at $+4.5\%$ decode latency.
With zero online operators, folded \textbf{\hadasmooth{} + SQ} already beats Baseline with $215$ Full $H$ or $47$ MLP down-projection rotations.
Pairing \hadasmooth{} with $47$ online rotations hits $61.18\%$ W8A8 and leads Baseline by $+10.19$~pp on W8A4.
Adding SQ saturates W8A8 within $\pm 0.43\%$ $\mathrm{SE}_8$ and keeps a $+3.82$~pp W8A4 lead in Appendix Tables~\ref{tab:app_lmeval_icml27_41}--\ref{tab:app_lmeval_tiers}.

\section{Extrapolating to MoE Routing Boundaries}
\label{sec:results_cleanroom}\label{sec:results_generalize}\label{sec:results_3b}

\begin{table}[!b]
\centering
\caption{\textbf{3B-A0.5B standard MoE routing suite at $10.0$B tokens per arm.}
Val CE in nat (disjoint test $+0.0041$~nat), final RMSNorm top-1 (\%), load max/mean skew, dead experts (\%), and router $\|G_{\text{cm}}\|_F^2/\|G\|_F^2$ (\%).
Best within $+0.003$~nat of baseline in \textbf{bold}.}
\label{tab:main_3b_moe}
\scriptsize
\renewcommand{\arraystretch}{0.89}
\setlength{\tabcolsep}{2.2pt}
\begin{tabular*}{\columnwidth}{@{\extracolsep{\fill}}lccccc@{}}
\toprule
Condition & Val & Norm & Load & Dead & Common- \\
(3B MoE) & CE $\downarrow$ & Top-1 $\downarrow$ & Skew $\downarrow$ & Experts $\downarrow$ & Mode $\downarrow$ \\
\midrule
\multicolumn{6}{@{}l@{}}{\emph{Load-Unconstrained Softmax (No Aux Loss)}} \\
Baseline & \textbf{2.2670} & 17.9 & 5.18 & 4.79 & 28.0 \\
+ Learnable Bias & 2.2676 & 18.0 & 5.07 & 5.18 & 28.2 \\
+ Router Hadamard & 2.2672 & \textbf{6.8} & 4.54 & 3.91 & 29.3 \\
\textbf{+ Router EMA} & 2.2691 & 16.6 & \textbf{2.71} & \textbf{0.00} & \textbf{0.03} \\
\midrule
\multicolumn{6}{@{}l@{}}{\emph{Switch Softmax + Aux $10^{-2}$ ($2\times 2$)}} \\
Baseline & 2.2757 & 17.7 & \textbf{1.10} & \textbf{0.00} & 30.0 \\
+ Router EMA & 2.2754 & 17.9 & 1.14 & \textbf{0.00} & \textbf{0.04} \\
\textbf{\hadasmooth{}} & 2.2712 & 9.8 & \textbf{1.10} & \textbf{0.00} & 27.1 \\
\textbf{\hadasmooth{} + EMA} & \textbf{2.2699} & \textbf{3.5} & 1.16 & \textbf{0.00} & \textbf{0.04} \\
\midrule
\multicolumn{6}{@{}l@{}}{\emph{DeepSeek Sigmoid + ALF ($2\times 2$ Boundary Test)}} \\
Baseline & 2.2606 & 16.3 & \textbf{1.08} & \textbf{0.00} & 31.6 \\
+ Router EMA$^\dagger$ & 2.2770 & 2.3$^\dagger$ & 1.31 & 0.00 & 0.05$^\dagger$ \\
\textbf{\hadasmooth{}} & \textbf{2.2595} & \textbf{5.5} & \textbf{1.08} & \textbf{0.00} & \textbf{28.4} \\
\hadasmooth{} + EMA$^\dagger$ & 2.2753 & 0.6$^\dagger$ & 1.32 & 0.00 & 0.05$^\dagger$ \\
\bottomrule
\end{tabular*}
\par\vspace{3pt}
\begin{minipage}{\columnwidth}
\scriptsize $^\dagger$Applying zero-mean centering on non-invariant Sigmoid+ALF degrades loss by $+0.016$~nat, drives $60\%$ rank-1 collapse by Proposition~\ref{prop:shift_invariance}, and inflates trunk $\|\mu\|_2$ by $2.5\times$, spiking $\max|x|$ to $688$ and All-W8A8 $\Delta\text{CE}$ by $2.9$--$5.5\times$ while diluting fractional Norm Top-1; excluded from bolding.
Oracle batch-mean, 1-Shared + Top-7, PTQ, and 8-task evaluation appear in Appendix Tables~\ref{tab:app_moe_router}--\ref{tab:app_moe_lmeval}.
\end{minipage}
\end{table}

We next test this shift-invariance criterion on a standard 3B-A0.5B MoE Transformer without MLA, 4-stream residuals, sandwich norms, or multi-token prediction (MTP).
This 16-layer pre-RMSNorm model uses RoPE, SwiGLU, $d = 1{,}024$, $E = 64$, top-$K = 8$, and an untied LM head, trained on $10.0$B FineWeb-Edu tokens per arm (Appendix~\ref{app:details}).
Muon updates 2D trunk weights; AdamW updates embeddings, norms, the LM head, and all 16 routers.
We evaluate 15 arms across three regimes, reporting 12 core arms in Table~\ref{tab:main_3b_moe} and full logs in Appendix Tables~\ref{tab:app_moe_router}--\ref{tab:app_moe_lmeval}: No-Aux Softmax, Switch Softmax+Aux \citep{fedus2022switch}, and Sigmoid+ALF \citep{wang2024auxiliarylossfree,deepseek2024v3}.
The last two form $2\times 2$ factorials crossing \hadasmooth{} with $H_{1024}$ against EMA centering from Eq.~\eqref{eq:router_ema_fold}.

\noindent\textbf{Unconstrained Softmax.}\enspace
Without an auxiliary loss, router $G_{\text{cm}}$ drives load skew and dead experts in Figure~\ref{fig:3b_moe_dichotomy}a--b and Table~\ref{tab:main_3b_moe}.
Learnable biases do not curb either, matching Proposition~\ref{prop:common_mode}(iii).
Router Hadamard lowers final RMSNorm top-1 share to $6.8\%$ by breaking co-adaptation with the LM head, yet preserves $\|H\mu\|_2 = \|\mu\|_2$, keeping $G_{\text{cm}}$ at $29.3\%$ and dead experts at $3.91\%$.
EMA centering cuts $G_{\text{cm}}$ $836\times$, eliminates dead experts, halves hotspot coverage from $65.9\%$ to $35.1\%$, and cuts dead experts on 1-Shared + Top-7 from $2.34\%$ to $0.10\%$, raising expert-parallel throughput $3.4\%$--$4.4\%$ in Appendix Table~\ref{tab:app_moe_router}.

\noindent\textbf{Switch Softmax+Aux.}\enspace
Combined \hadasmooth{} and EMA lowers Val CE by $0.0058$~nat and test loss by $0.0059$~nat, cuts final RMSNorm top-1 share $5.0\times$ to $3.5\%$ at peak $129.7$, and cuts residual INT8 $\Delta\text{CE}$ $3.2\times$.
Mutual information $I(E; X)$ rises $+10\%$ (${\sim}3\%$ step cost, $0\%$ folded), reaching the best Switch 8-task score ($47.22\%$, Appendix Tables~\ref{tab:app_moe_probes}--\ref{tab:app_moe_lmeval}).

\noindent\textbf{Sigmoid+ALF boundary test.}\enspace
Without EMA, \hadasmooth{} + Sigmoid+ALF yields the best 3B model, reaching $2.2595$ validation loss and $47.92\%$ 8-task accuracy, highest $I(E; X) = 0.780$, $5.6\times$ lower residual-mean top-1 share, and $6.4\times$ lower residual-INT8 $\Delta\text{CE}$.
Enabling EMA confirms Proposition~\ref{prop:shift_invariance}(iii) in Figure~\ref{fig:3b_moe_dichotomy}c and Appendix Table~\ref{tab:app_moe_shift_inv}: stripping the $-3.10$ negative mean logit pins logits near $-0.22$ and drives $60\%$ collapse, or $61\%$ with \hadasmooth{}.
Sign updates shift ALF's post-sigmoid bias $b_{\text{dyn}}$ uniformly upward per layer without adding a pre-sigmoid offset.

Under RMSNorm at 10B tokens, static W8A8 $\Delta\text{CE}$ stays mild while residual, all-linear, and 4-bit errors drop $1.5$--$6.4\times$ (Table~\ref{tab:app_moe_probes}a).
Folding holds router error $\le 5.68\times 10^{-14}$ and bf16 KL $\le 6.09\times 10^{-5}$; FP64 probes verify unrotated key cancellation ($10^{-30}$ synthetic, $10^{-13}$ FP32, $10^{-7}$ bf16; Table~\ref{tab:app_attn_termA}).

\section{Related Work}
\label{sec:related}

\paragraph{Massive activations and sinks.}
Early work ties BERT and GPT-2 outliers to normalization, frequency skew, and Adam \citep{kovaleva2021bert,puccetti2022outlier,dettmers2022llm}.
Later studies link spikes to attention sinks \citep{sun2024massive,xiao2024streamingllm}, registers \citep{darcet2024registers}, dormant heads \citep{guo2024activedormant}, sink emergence \citep{gu2025sink}, gradient sinks \citep{chen2026gradientsinks}, norm growth \citep{sun2026anatomy}, and rescaling \citep{qiu2026rescaling,qwen2026qwen38next}.
Our Frozen-Head and sink-free controls (\S\ref{sec:results_controls}) show that a trained AdamW LM head alone rebuilds the dominant coordinate atop Muon trunks.

\paragraph{LM-head geometry and Muon.}
Unembeddings encode frequency and confidence \citep{land2024magikarp,macocco2025outlierheuristic,stolfo2024confidence,menon2021longtail}, whereas whole-row rare-token clustering persists after spike removal in our 9B audit (AUROC $0.999$; Appendix~\ref{app:freeze_gamma}).
Modern pipelines pair Muon trunks \citep{jordan2024muon,liu2025moonlight} with AdamW heads and routers \citep{loshchilov2019adamw,mcclendon2026lifecycle}, plus QK-Norm \citep{dehghani2023vit22b,wortsman2024proxies} or QK-Clip \citep{kimi2025k2}.
Unlike row pooling \citep{zhang2025adammini} or Outlier-Safe Pre-Training (OSP; \citealp{park2025osp}), our decouplings preserve AdamW and fold \mbox{offline.}

\paragraph{Quantization rotations.}
PTQ spans reconstruction \citep{frantar2023gptq,lin2024awq}, scale migration \citep{xiao2023smoothquant,shao2024omniquant}, and rotations \citep{chee2023quip,tseng2024quipsharp,ashkboos2024quarot,liu2025spinquant,lin2024duquant,sun2025flatquant,hu2025ostquant}.
Training-time work modifies attention \citep{bondarenko2023quantizable}, integer flows \citep{xi2023int4,xi2024jetfire}, FP8 \citep{micikevicius2022fp8,rouhani2023microscaling,fishman2025scalingfp8}, or trunk Hadamards \citep{ashkboos2025halo}, noting SwiGLU \citep{shazeer2020swiglu} MLP down-projection spikes.
Folding offline, \hadasmooth{} compounds with SmoothQuant and MLP down-projection rotations.

\paragraph{MoE routing balance.}
MoE routers prevent collapse via auxiliary losses \citep{fedus2022switch} or post-sigmoid biases \citep{wang2024auxiliarylossfree,deepseek2024v3}.
We trace router skew to rank-1 common-mode gradients outpacing biases; shift invariance explains why EMA balances Softmax routers yet collapses Sigmoid+ALF without altering the loss.

\section{Conclusion and Limitations}
\label{sec:discussion}

Linear projections before softmax or sigmoid gates read nonzero-mean activations and receive rank-1 common-mode gradients whose AdamW updates outpace biases by $\|\mu\|_1 : 1$.
At the LM head, AdamW asymmetry aligns return gradients with residual coordinates and drives late massive activations despite Muon trunks.
\hadasmooth{} and Dual-Hadamard break head--residual alignment and fold offline at zero runtime cost.
At 9B MoE scale, folded \hadasmooth{} cuts deep channel concentration $54\times$, recovers up to $8.5$~pp of low-bit 8-task accuracy at zero overhead, and compounds with SmoothQuant and MLP down-projection rotations.
Pointwise shift invariance explains why unrotated NoPE keys self-cancel common-mode gradients while Sigmoid+ALF needs negative mean logits; it yields foldable EMA centering that removes dead experts on load-unconstrained 3B Softmax MoE.

\paragraph{Limitations.}
On 163M AdamW trunks, \hadasmooth{} clears the final-layer spike while middle-layer outliers remain (Appendix Table~\ref{tab:app_adamw_trunk}).
Accuracy uses simulated PTQ while INT8 latency runs on GPUs without native FP4, leaving native 4-bit execution, large tied pretraining, and 9B \texttt{RowAdam}+Frozen-$\gamma$ open.
On 3B MoE, static W8A8 stays near noise while residual and 4-bit errors drop $1.5$--$6.4\times$.
Learnable pre-sigmoid offsets on Sigmoid+ALF and larger-scale Softmax EMA centering remain open.
Queries ($W_Q, W_{UQ}$) and rotary keys ($W_K^{\text{RoPE}}, W_{KR}$) still rely on QK-Norm \citep{dehghani2023vit22b,wortsman2024proxies} or QK-Clip \citep{kimi2025k2}.
\label{sec:end_body}

\clearpage
\section*{Impact Statement}
This paper traces massive activations in language model pretraining to common-mode gradients before softmax gates.
We eliminate them via fixed Hadamard rotations that fold offline into deployed weights, alongside foldable mean centering for Softmax MoE routers.
Eliminating late-layer activation spikes enables accurate low-bit integer quantization at zero inference overhead, which lowers the memory and energy cost of serving large models on commodity hardware.
This work introduces no new data collection or dual-use risks beyond standard language model pretraining and compression.

\bibliography{references}
\bibliographystyle{icml2027}

\clearpage
\appendix
\raggedbottom
\sloppy
\setlength{\parskip}{0.9pt plus 0pt minus 0.2pt}
\setlength{\dbltextfloatsep}{2.4pt plus 0.4pt minus 0.4pt}
\setlength{\emergencystretch}{2.5em}
\setcounter{dbltopnumber}{3}
\setcounter{topnumber}{2}
\setcounter{totalnumber}{4}
\renewcommand{\dbltopfraction}{0.92}
\renewcommand{\dblfloatpagefraction}{0.70}
\makeatletter
\setlength{\@fptop}{0pt}
\setlength{\@fpsep}{8pt}
\setlength{\@fpbot}{0pt plus 1fil}
\setlength{\@dblfptop}{0pt}
\setlength{\@dblfpsep}{8pt}
\setlength{\@dblfpbot}{0pt plus 1fil}
\makeatother
\section{Proofs and Controlled Dense Ablations}

\subsection{Proofs of Propositions~\ref{prop:common_mode} and~\ref{prop:shift_invariance} and EMA Convexity}
\label{app:proofs}

\paragraph{Proof of Proposition~\ref{prop:common_mode}.}
\emph{(i) Exact decomposition.} Writing $h_t = \mu + \tilde h_t$ with $\E_t[\tilde h_t] = \mathbf{0}$ and using linearity of expectation yields
\begin{equation*}
\begin{aligned}
    G &= \E_t[\delta_t (\mu + \tilde h_t)^\top] \\
      &= \E_t[\delta_t]\mu^\top + \E_t[\delta_t \tilde h_t^\top] = \bar\delta\,\mu^\top + \Cov_t(\delta_t, h_t).
\end{aligned}
\end{equation*}
The same identity holds over any finite batch $\mathcal{B}$ since $\frac{1}{|\mathcal{B}|}\sum_{t\in\mathcal{B}} (h_t - \mubar) = \mathbf{0}$.
By the chain rule, $\bar g = W^\top \bar\delta$ and $\nabla_b L = \bar\delta$.
For any $Q \in O(d)$, $\|Q\mu\|_2 = \|\mu\|_2$ and $\|G_{\text{cm}} Q^\top\|_F^2 = \operatorname{tr}(\mu \bar\delta^\top \bar\delta \mu^\top Q^\top Q) = \|G_{\text{cm}}\|_F^2$.

\emph{(ii) Persistence under explicit priors.}
Under cross-entropy softmax with fixed prior $\pi \in \Delta^{V-1}$, write $z_{t,k}(a) = a_k + \tilde c_{t,k} + \log \pi_k$ with $a_k = w_k^\top \mu$ and $\tilde c_{t,k} = w_k^\top(h_t - \mu)$, and denote $Z_t(a) = \sum_{k=1}^V \pi_k e^{a_k + \tilde c_{t,k}}$ and $p_{t,j}(a) = \pi_j e^{a_j + \tilde c_{t,j}} / Z_t(a)$.
Evaluating at $a \equiv \mathbf{0}$ gives $\E_t[p_{t,j}(\mathbf{0})] = \pi_j \E_t[Z_t(\mathbf{0})^{-1} e^{\tilde c_{t,j}}]$; even at $\pi = f$, zero intercepts violate marginal calibration $\E_t[p_{t,j}(\mathbf{0})] = f_j$ whenever $\E_t[Z_t(\mathbf{0})^{-1} e^{\tilde c_{t,j}}]$ varies across rows $j$ or a smoothing floor assigns $\pi_j > f_j = 0$.
The expected cross-entropy objective over the intercept vector $a$, $\Phi(a) := \E_t[\log \sum_{k=1}^V \pi_k e^{a_k + \tilde c_{t,k}}] - \sum_{j=1}^V f_j a_j$, has gradient $\nabla_{a_j}\Phi(a) = \E_t[p_{t,j}(a)] - f_j$ and is strictly convex on $\{a \in \R^V : a \perp \mathbf{1}_V\}$ (with $\mathrm{Hess}\,\Phi(a) = \E_t[\operatorname{diag}(p_t) - p_t p_t^\top] \succ 0$ on $\mathbf{1}_V^\perp$ whenever $\pi_k > 0$).
Whenever $\nabla\Phi(\mathbf{0}) \neq \mathbf{0}$, strict convexity on $a \perp \mathbf{1}_V$ guarantees a unique nonzero stationary intercept $a^* \neq \mathbf{0}$ (on the positive-frequency support, and $a_j \to -\infty$ when $\pi_j > f_j = 0$).
On every finite batch $\mathcal{B}$, multinomial sampling variance also gives $\hat\delta^{(\mathcal{B})}_j = \hat p^{(\mathcal{B})}_j - \hat f^{(\mathcal{B})}_j \neq 0$ even when $b = \log\pi$.

\emph{(iii) Coordinate-wise AdamW step-size asymmetry.}
Under a pure common-mode step $G_j = \bar\delta_j \mu$ and $\nabla_{b_j} L = \bar\delta_j$ from zero weights and moments with $\beta_1, \beta_2 \in (0, 1)$, bias-corrected Adam moments satisfy $\hat m_{w_{j,c}} = \bar\delta_j \mu_c$ and $\sqrt{\hat v_{w_{j,c}}} = |\bar\delta_j \mu_c|$.
Thus for $\varepsilon > 0$,
\begin{equation*}
\begin{aligned}
    \Delta w_j^\top \mu &= -\eta \operatorname{sign}(\bar\delta_j) \sum_{c=1}^d \frac{\mu_c^2}{|\mu_c| + \varepsilon / |\bar\delta_j|} \\
    &\xrightarrow{\varepsilon \to 0^+} -\eta \operatorname{sign}(\bar\delta_j)\|\mu\|_1,
\end{aligned}
\end{equation*}
whereas $|\Delta b_j| = \eta |\bar\delta_j| / (|\bar\delta_j| + \varepsilon) \to \eta$.
The ratio $|\Delta(w_j^\top \mu)| / |\Delta b_j| = \|\mu\|_1$ scales as $\Theta(\sqrt{d})\|\mu\|_2$ for dense $\mu$.
\hfill$\square$

\paragraph{Proof of Proposition~\ref{prop:shift_invariance}.}
\emph{(i) Shift-invariance criterion.}
On an open shift-invariant domain $U \subseteq \R^M$, the Fundamental Theorem of Calculus along $c \mapsto z + c\mathbf{1}_M$ gives $f(z + c\mathbf{1}_M) - f(z) = \int_0^c (Df(z + s\mathbf{1}_M))\mathbf{1}_M\,ds$.
That integral vanishes for all $z \in U$ and $c \in \R$ if and only if $(Df(z))\mathbf{1}_M \equiv \mathbf{0}$.
By the chain rule $\delta_t^\top = (\partial \mathcal{L} / \partial f)^\top Df(z_t)$, vanishing holds for all smooth $\mathcal{L}$ if and only if $\mathbf{1}_M^\top \delta_t \equiv 0$.
Consequently $\mathbf{1}_M^\top G = \mathbf{0}^\top$ and $\mathbf{1}_M^\top G_{\text{cm}} = \mathbf{0}^\top$. The 1D across-row mean $\bar w^\top \mu$ with $\bar w = \frac{1}{M}W^\top\mathbf{1}_M$ drops out of $f(z_t)$.
Input centering $z_t' = W(h_t - \mu)$ eliminates $G_{\text{cm}}$ by zeroing all $M$ mean logits $\E_t[z_t'] = \mathbf{0}$, including the $M{-}1$ differential intercepts $(w_i - \bar w)^\top \mu$.
Balanced Softmax routers exploit this zero-mean property directly and fold identically by matrix linearity into $-W_r\mu$.
Zipfian LM heads require nonzero differential intercepts $(w_i - \bar w)^\top \mu \neq 0$, so they use LM-head basis rotation instead of centering.

\emph{(ii) Shift-invariant boundaries and causal attention.}
Both full-vocabulary Softmax and Top-$K$ Softmax away from Top-$K$ ties, with or without full-softmax Switch auxiliary loss, depend only on logit differences $z_{t,i} - z_{t,j}$, so $\mathbf{1}^\top \delta_t \equiv 0$.
In causal attention with $z_{t,s} = d_h^{-1/2} q_t^\top k_s$ and $1 \le s \le t \le T$, per-query softmax shift invariance gives $\sum_{s=1}^t \gamma_{t,s} \equiv 0$ for every query $t$.
Exchanging the triangular sum $\sum_{s=1}^T \sum_{t=s}^T = \sum_{t=1}^T \sum_{s=1}^t$ yields
\begin{equation*}
\begin{aligned}
    \sum_{s=1}^T \frac{\partial L}{\partial k_s}
    &= d_h^{-1/2} \sum_{s=1}^T \sum_{t=s}^T \gamma_{t,s} q_t \\
    &= d_h^{-1/2} \sum_{t=1}^T q_t \!\left(\sum_{s=1}^t \gamma_{t,s}\right) \equiv \mathbf{0},
\end{aligned}
\end{equation*}
so $G_{\text{cm}}(W_K^{\text{NoPE}}) = (\frac{1}{T}\sum_s \partial L/\partial k_s)\mu^\top \equiv \mathbf{0}$, and identically for MLA $W_{UK}$.
For position-dependent rotary keys $k_s = R_s W_K^{\text{RoPE}} h_s$, the factor $R_s^\top$ stays inside the inner sum, leaving $\sum_{t=1}^T (\sum_{s=1}^t \gamma_{t,s} R_s^\top) q_t \neq \mathbf{0}$ and restoring nonzero $G_{\text{cm}}$ on $W_K^{\text{RoPE}}$ and $W_{KR}$.
For attention queries ($W_Q, W_{UQ}$), $\sum_{t=1}^T \partial L/\partial q_t = d_h^{-1/2}\sum_{t=1}^T \sum_{s=1}^t \gamma_{t,s} k_s$ weights position-varying keys $k_s$ by $\gamma_{t,s}$ and remains nonzero even without RoPE.

\emph{(iii) Non-invariant Sigmoid + Top-$K$ normalization.}
On an open neighborhood avoiding Top-$K$ ties, where $b_{\text{dyn}}$ enters post-sigmoid selection, $g_{t,e} = \gamma_{\text{scale}}\, s_{t,e} / \sum_{j\in\mathcal{T}_t} s_{t,j}$ is homogeneous of degree~0 in $s_t$; the $10^{-4}$ sequence auxiliary term is likewise zero-mean shifted away from main loss.
By Euler's homogeneous function theorem, $\sum_{e\in\mathcal{T}_t} s_{t,e} (\partial L_{\text{main},t}/\partial s_{t,e}) = 0$.
Since $s_{t,e} = \sigma(z_{t,e})$ has derivative $s_{t,e}(1 - s_{t,e})$,
\begin{equation*}
\begin{aligned}
    \mathbf{1}_E^\top \delta_t^{\text{main}}
    &= \sum_{e\in\mathcal{T}_t} s_{t,e}(1 - s_{t,e})\frac{\partial L_{\text{main},t}}{\partial s_{t,e}} \\
    &= -\sum_{e\in\mathcal{T}_t} s_{t,e}^2 \frac{\partial L_{\text{main},t}}{\partial s_{t,e}} > 0
\end{aligned}
\end{equation*}
whenever higher-scoring selected experts reduce main loss relative to the Top-$K$ mean.
Uncentered routers therefore settle at a negative intercept $\bar w^\top \mu < 0$ in the sparse $\sigma(z) \approx e^z$ regime.
Without a free pre-sigmoid offset, centering $z_t = W_r(h_t - \tilde\mu)$ with a running mean $\tilde\mu \approx \mu$ pins $\E_t[z_t] \approx \mathbf{0}$ near $\sigma(0) = 0.5$, leaving $\mathbf{1}_E^\top \bar\delta^{\text{main}} > 0$ unopposed to collapse rows along $-\mu$.
\hfill$\square$

\paragraph{Exact convex-weight induction for dynamic-warmup EMA.}
With $\beta_k = \min(0.99, 1 - 1/(k+5))$, $P_0 = 1$, $P_k = \prod_{j=1}^k \beta_j$, and $\hat\mu_{\text{ema}}^{(0)} = \mathbf{0}$, we claim $\hat\mu_{\text{ema}}^{(k)} = \sum_{i=1}^k \alpha_{k,i}\mu_{\text{batch}}^{(i)}$ with $\alpha_{k,i} \ge 0$ and $\sum_{i=1}^k \alpha_{k,i} = 1 - P_k$.
At $k=1$, the weight is $1 - \beta_1 = 1 - P_1$; assuming the claim at $k-1$, step $k$ sums to $\beta_k (1 - P_{k-1}) + (1 - \beta_k) = 1 - P_k$.
Thus $\hat\mu_{\text{corr}}^{(k)} = \hat\mu_{\text{ema}}^{(k)} / (1 - P_k)$ is an exact convex combination for all $k \ge 1$.\hfill$\square$

\subsection{High-LR Stress Suite and Per-Seed Dense Controls}
\label{app:lr_stress}

\begin{table*}[t]
\centering
\caption{\textbf{Full 12-run $1\times$/$2\times$/$4\times$ learning-rate sweep (163M dense GPT-2, 1.5k steps).} Max sink denotes peak first-token attention-sink weight across heads and layers; best result per LR multiplier within Muon-trunk arms in \textbf{bold}.}
\label{tab:app_lr_stress}
\footnotesize
\renewcommand{\arraystretch}{0.88}
\setlength{\tabcolsep}{2.2pt}
\begin{tabular*}{\textwidth}{@{\extracolsep{\fill}}llccccc@{}}
\toprule
LR mult. & Arm (163M Dense GPT-2) & Val@1.5k $\downarrow$ & Final-layer top-1 $\downarrow$ & Final-layer $\mu_1$ $\downarrow$ & Peak max/med $\downarrow$ & Max sink \\
\midrule
\multirow{4}{*}{$1\times$}
 & AdamW Trunk Baseline & 4.0037 & 0.0215 & 0.1206 & 73.7 & 0.119 \\
 & Muon Trunk Baseline & \textbf{4.0030} & 0.0271 & 0.1460 & 27.7 & 0.058 \\
 & Muon + \hadasmooth{} & 4.0113 & 0.0084 & 0.0450 & 18.1 & 0.076 \\
 & Muon + Stop-Grad Mean & 4.0196 & \textbf{0.0072} & \textbf{0.0175} & \textbf{18.0} & 0.048 \\
\midrule
\multirow{4}{*}{$2\times$}
 & AdamW Trunk Baseline & 3.8666 & 0.1792 & 0.5930 & 132.7 & 0.143 \\
 & Muon Trunk Baseline & 3.8477 & 0.1552 & 0.5524 & 59.3 & 0.094 \\
 & Muon + \hadasmooth{} & \textbf{3.8469} & \textbf{0.0047} & \textbf{0.0155} & 21.1 & 0.116 \\
 & Muon + Stop-Grad Mean & 3.8597 & 0.0164 & 0.0290 & \textbf{19.2} & 0.096 \\
\midrule
\multirow{4}{*}{$4\times$}
 & AdamW Trunk Baseline & 3.8652 & 0.2167 & 0.4720 & 141.9 & 0.130 \\
 & Muon Trunk Baseline & 3.7652 & 0.3524 & 0.8268 & 98.0 & 0.171 \\
 & Muon + \hadasmooth{} & \textbf{3.7544} & \textbf{0.0092} & \textbf{0.0236} & \textbf{20.3} & 0.210 \\
 & Muon + Stop-Grad Mean & 3.7723 & 0.1108 & 0.1586 & 45.5 & 0.227 \\
\bottomrule
\end{tabular*}
\end{table*}

\begin{table*}[!t]
\centering
\caption{\textbf{Full per-seed dense controls: 163M Muon-trunk (4k), 163M AdamW-trunk (4k), and 110M tied-embedding $4\times$ LR (1.5k).} Every slash ($a / b$) denotes two independent seeds. Explicit biases and fixed unigram priors retain strong late-layer spikes through full 4k cosine decay, while on an AdamW trunk \hadasmooth{} suppresses the final-layer spike $5.5$--$6.0\times$ without removing mid-trunk AdamW outliers in blocks~3--9.}
\label{tab:app_adamw_trunk}
\scriptsize
\renewcommand{\arraystretch}{0.86}
\setlength{\tabcolsep}{2.2pt}
\begin{tabular*}{\textwidth}{@{\extracolsep{\fill}}llcccc@{}}
\toprule
Regime & Condition & Val loss (nat) $\downarrow$ & Final-layer $\mu_1$ $\downarrow$ & Head-basis $\mu_1$ & Peak max/med $\downarrow$ \\
\midrule
\multirow{7}{*}{163M Muon, 4k (FineWeb)}
 & Baseline & 3.730 / 3.731 & 0.299 / 0.262 & 0.173 / 0.166 & 39 / 40 \\
 & Fixed Unigram Prior $\mathrm{CE}(z_t + \log f)$ & 3.729 / 3.727 & 0.329 / 0.678 & --- & 43 / 63 \\
 & i.i.d.\ Uniform Targets (zero skew) & 10.825 / 10.825 & 0.643 / 0.389 & 0.014$^\star$ & 590 / 473 \\
 & Stop-Grad Mean (Eq.~\eqref{eq:stopgrad_mean}) & 3.746 / 3.749 & 0.024 / 0.022 & 0.029 / 0.022 & 21 / 22 \\
 & \texttt{RowAdam} head & 3.733 & 0.120 & 0.063 & 26 \\
 & \textbf{\hadasmooth{}} & 3.731 / 3.731 & 0.049 / 0.034 & 0.449 / 0.168 & 22 / 27 \\
 & Sink-Free Attention (key/val bias) & 3.729 & 0.310 & 0.177 & 40 \\
\midrule
\multirow{3}{*}{163M Muon, 4k (FineWeb-Edu)}
 & Baseline (bias-free, s1) & 3.4010 & 0.2418 & 0.1282 & 32.1 \\
 & +Vocab Bias (zero-init, s1 / s2)$^\S$ & 3.4078 / 3.4017 & 0.2908 / 0.1319 & 0.1780 / 0.0821 & 37.6 / 25.4 \\
 & +Vocab Bias ($\log f$-init, s1 / s2)$^\S$ & 3.4021 / 3.4046 & 0.3843 / 0.2204 & 0.2259 / 0.1341 & 36.5 / 26.2 \\
\midrule
\multirow{7}{*}{163M AdamW, 4k}
 & Baseline (bias-free) & 3.692 / 3.678 & 0.356 / 0.495 & 0.237 / 0.289 & 115 / 93 \\
 & +Vocab Bias (zero-init) & 3.687 & 0.323 & --- & 137 \\
 & +Vocab Bias ($\log f$-init) & 3.656 & 0.242$^\dagger$ & --- & 143 \\
 & Fixed Unigram Prior $\mathrm{CE}(z_t + \log f)$ & 3.657 & 0.367$^\ddagger$ & --- & 169 \\
 & Stop-Grad Mean (Eq.~\eqref{eq:stopgrad_mean}) & 3.684 / 3.683 & 0.024 / 0.019 & 0.023 / 0.019 & 106 / 87 \\
 & \texttt{RowAdam} head & 3.691 & 0.552 & 0.231 & 116 \\
 & \textbf{\hadasmooth{}} & 3.682 / 3.690 & 0.065 / 0.083 & 0.107 / 0.177 & 111 / 104 \\
\midrule
\multirow{2}{*}{110M Tied, $4\times$ (1.5k)}
 & Tied Baseline ($E = W$) & 3.0193 / 3.0294 & 0.7620 / 0.3306 & 0.6263 / 0.2179 & 63.1 / 48.5 \\
 & \textbf{Tied + Dual-Hadamard} (Eq.~\eqref{eq:dual_hadamard}) & 3.0350 / 3.0281 & 0.0215 / 0.0197 & 0.2704 / 0.5351 & 26.0 / 22.9 \\
\bottomrule
\end{tabular*}
\par\vspace{3pt}
\begin{minipage}{\textwidth}
\scriptsize $^\star$Seed-1 head-basis audit: with zero unigram skew, final LayerNorm actively cancels the winning residual channel with $\gamma_{c^*} = 0.043$ on seed~1 and $0.054$ on seed~2 while shift $\beta$ cancels the mean at $\cos = -0.998$, flattening post-LN head input to $0.014$ while freezing pre-LN coordinate concentration.
$^\dagger$Maximum across layers $\mu_1 = 0.496$. $^\ddagger$Maximum across layers $\mu_1 = 0.386$. $^\S$FineWeb-Edu Block~A2 bias diagnostics: zero-init achieves $\mathrm{corr}(b,\log f) = 0.7246 / 0.7239$ and $\|b\|_\infty = 0.1376 / 0.1404$ with $\|\Delta b\|_2 = 8.97 / 8.98$; $\log f$-init achieves $\mathrm{corr} = 0.9999 / 0.9999$ and $\|b\|_\infty = 9.5746 / 9.5741$ with $\|\Delta b\|_2 = 5.28 / 5.26$.
\end{minipage}
\end{table*}

Table~\ref{tab:app_lr_stress} lists all 12 runs of the 163M dense GPT-2 $1\times$/$2\times$/$4\times$ learning-rate stress suite on FineWeb.
Each run trains 1,500 steps under a 4,000-step cosine horizon with zero interior spikes above $0.1$~nat.
Table~\ref{tab:app_adamw_trunk} reports per-seed controls across 163M Muon and AdamW trunks at 4k steps.
It also lists 110M tied models at $1\times$ LR for 4k steps and $4\times$ LR for 1.5k steps.
Two patterns stand out.
On an AdamW trunk, \texttt{RowAdam} on the head leaves final-layer $\mu_1 = 0.552$ because AdamW still forms outliers in blocks~3--9.
LM-head basis rotation via \hadasmooth{} still cuts final-layer $\mu_1$ by $5.5$--$6.0\times$, reaching $0.065$ and $0.083$.
On 110M tied models, $1\times$ LR at 4k steps keeps head $\mu_1 = 0.047$ under Dual-Hadamard as shared updates and cosine decay disperse the intercept.
At $4\times$ LR and 1.5k steps, the split between head and residual stays $18$--$39\times$, with head $\mu_1$ at $0.270$ and $0.535$.

\section{Symmetric 9B \texorpdfstring{$2\times 2$}{2x2} Factorial and Multi-Location Probes}
\label{app:freeze_gamma}

\begin{figure*}[t]
    \centering
    \includegraphics[width=\textwidth]{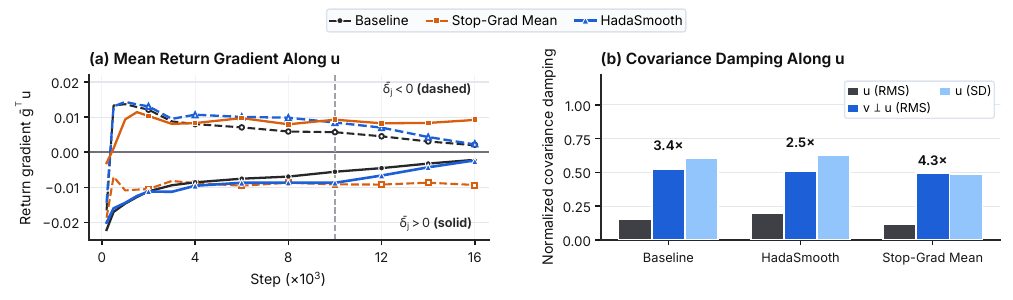}
    \caption{\textbf{Online mean return gradient along $u$ and covariance damping on 9B MoE (16k steps).}
    (a)~$\bar g^\top u$ split by $\bar\delta_j$ sign ($\bar\delta_j > 0$ solid and $\bar\delta_j < 0$ dashed): Baseline and \hadasmooth{} settle near balance; Stop-Grad flips sign.
    (b)~Covariance damping $\|\Cov_t(p_t, h_t^\top \xi)\|_2$ normalized by $\rms(h_t^\top \xi)$ vs.\ $\mathrm{SD}(h_t^\top u)$ (\texttt{u (SD)}) on 16 disjoint sequences ($v \perp u$, $\max|u^\top v| < 10^{-8}$). Low $\mathrm{CV}(h_t^\top u)$ cuts per-RMS damping ($v{\perp}u$ vs.\ $u$) by $2.5\times$ on \hadasmooth{}, $3.4\times$ on Base, and $4.3\times$ on Stop-Grad.}
    \label{fig:feedback_16k}
\end{figure*}

\begin{figure*}[t]
    \centering
    \includegraphics[width=\textwidth]{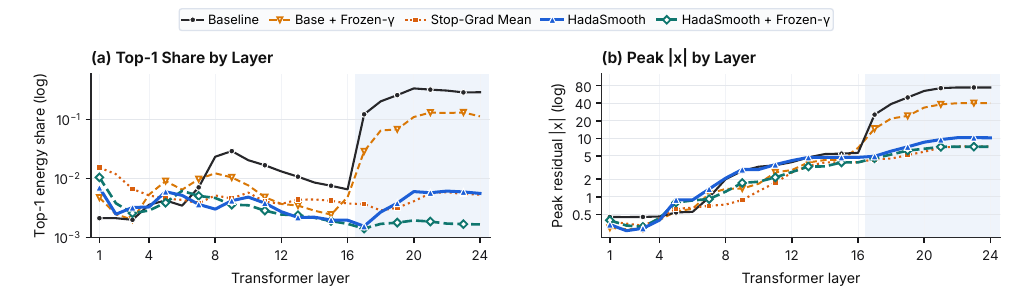}
    \caption{\textbf{Late-layer massive activations localize to layers 17--24 in the 16k 64-sequence probe.}
    Layers 1--16 stay below $0.03$; Baseline and Frozen-$\gamma$ surge after shaded layer~16, while \hadasmooth{} and Stop-Grad stay suppressed in (a)~top-1 share and (b)~log peak $\max|x|$.}
    \label{fig:depth_16k}
\end{figure*}

\begin{figure*}[t]
    \centering
    \includegraphics[width=\textwidth]{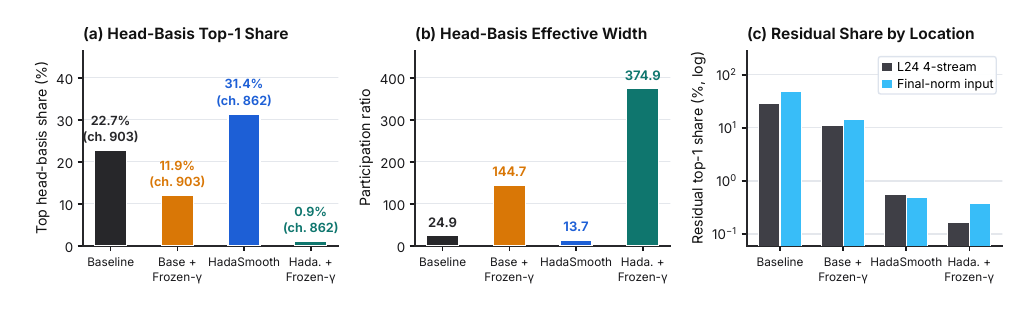}
    \caption{\textbf{Symmetric 9B $2\times 2$ factorial at 16k steps on the 64-sequence probe.}
    (a)~Median-confidence head-basis top-1 share: Frozen-$\gamma$ keeps ch.~903 at $11.9\%$; \hadasmooth{}+Frozen-$\gamma$ dissolves ch.~862 by $34\times$ from $31.4\%$ to $0.9\%$.
    (b)~Participation ratio jumps $27\times$ from $13.7$ to $374.9$.
    (c)~Residual share across 4-stream layer-24 at width $5{,}120$ vs.\ final RMSNorm input at width $1{,}280$.}
    \label{fig:appendix_freeze}
\end{figure*}

Table~\ref{tab:three_link} summarizes the conceptual comparison across controlled interventions on the three serial LM-head mechanisms.
We evaluate the symmetric 9B $2\times 2$ factorial at 16k steps on identical 64-sequence probes totaling $261{,}899$ tokens in Figure~\ref{fig:appendix_freeze}.
This separates Head AdamW symmetry breaking from the dual role of trainable gain $\gamma$.
Table~\ref{tab:app_9b_taps} reconciles online batch scalars, validation passes, and probe locations, comparing the 4-stream layer-24 output ($5{,}120$-d) with the final RMSNorm input ($1{,}280$-d); Figures~\ref{fig:feedback_16k}--\ref{fig:depth_16k} track online return gradients, covariance damping, and layer-wise concentration.

\begin{table*}[t]
\centering
\caption{\textbf{Conceptual comparison of controlled cuts across the three serial LM-head mechanisms.} Disrupting any mechanism suppresses the dominant residual channel, but only LM-head basis rotation \hadasmooth{} eliminates residual spikes at zero parameter cost, zero inference overhead, and matched or improved accuracy. Full quantitative endpoints appear in Tables~\ref{tab:tied_110m} and~\ref{tab:main_9b} and Appendix~\ref{app:freeze_gamma}.}
\label{tab:three_link}
\scriptsize
\renewcommand{\arraystretch}{0.84}
\setlength{\tabcolsep}{2.2pt}
\begin{tabular*}{\textwidth}{@{\extracolsep{\fill}}llllccc@{}}
\toprule
Intervention & Mechanism decoupled & Residual basis & Head basis & Extra params & Runtime $H$ & Key trade-off \\
\midrule
Baseline & None & Spiked (ch~903) & Spiked (ch~903) & 0 & None & Severe integer PTQ collapse \\
Stop-Grad Mean & Common-mode gradient $G_{\text{cm}}$ & Flat & Flat & 0 & None & Hurts val, W8A8, and $4\times$ LR \\
\texttt{RowAdam} head & Head AdamW (primary) & Reduced ($2\times$) & Reduced & 0 & None & Alters head opt.; $\gamma$ remains \\
Baseline + Frozen-$\gamma$ & RMSNorm gain $\gamma$ (amplifier) & Spiked (damped) & Spiked (ch~903) & 0 & None & Confirms AdamW is primary \\
\textbf{\hadasmooth{}} & \textbf{Basis alignment} & \textbf{Flat ($54\times\downarrow$)} & Relocated (ch~862) & \textbf{0} & \textbf{Folded offline} & \textbf{Matches bf16; zero-overhead folded PTQ} \\
\hadasmooth{} + Frozen-$\gamma$ & Basis alignment + $\gamma$ norm & Flat ($207\times\downarrow$) & Dissolved ($34\times\downarrow$) & 0 & Folded offline & Tightest norm; top INT8/W8A4 \\
\bottomrule
\end{tabular*}
\end{table*}

\begin{table*}[t]
\centering
\caption{\textbf{Complete 9B 16k online-monitor and multi-location reconciliation.} Supplements Table~\ref{tab:main_9b} with periodic vs.\ final validation passes, online training-batch endpoints, head/residual L1 gradient shares, zero-frequency token probability mass, centered log-partition spread $\log\sum_j e^{z_j} - \bar z$, and merged final RMSNorm input measurements from the 64-sequence probe. Best value per directional row in \textbf{bold}.}
\label{tab:app_9b_taps}
\scriptsize
\renewcommand{\arraystretch}{0.78}
\setlength{\tabcolsep}{2.2pt}
\begin{tabular*}{\textwidth}{@{\extracolsep{\fill}}lccccc@{}}
\toprule
Metric at 16k steps (9B MoE) & Baseline & Base + Frozen-$\gamma$ & Stop-Grad Mean & \textbf{\hadasmooth{}} & Hada. + Frozen-$\gamma$ \\
\midrule
Periodic / final validation loss (nat) $\downarrow$ & \textbf{2.0716} / \textbf{2.0682} & 2.0733 / 2.0698 & 2.0765 / 2.0731 & 2.0734 / 2.0700 & 2.0737 / 2.0703 \\
L24 top-1 share (train batch) $\downarrow$ & 0.2837 & --- & 0.00531 & 0.00526 & \textbf{0.00137} \\
L24 peak $\max|x|$ (train batch) $\downarrow$ & 84.8 & 49.8 & \textbf{7.4} & 10.0 & 8.9 \\
L24 $\mathrm{MVF}$ (train batch) $\downarrow$ & 0.550 & --- & 0.363 & 0.332 & \textbf{0.274} \\
Head / Residual L1 share ($\shareH / \shareR$) & 0.0636 / 0.0636 & --- & 0.0049 / 0.0049 & 0.0776 / \textbf{0.0022} & --- \\
Zero-frequency token probability mass $\downarrow$ & \textbf{$2.8 \times 10^{-7}$} & --- & $1.9 \times 10^{-6}$ & $3.4 \times 10^{-7}$ & --- \\
Centered log-partition spread (nat) & 23.80 & 22.69 & 22.41 & 23.73 & 22.75 \\
\midrule
Merged Final RMSNorm input top-1 (64-seq) $\downarrow$ & 0.4877 & 0.1438 & 0.00756 & 0.00480 & \textbf{0.00373} \\
Merged Final RMSNorm input $\mathrm{MVF}$ (64-seq) $\downarrow$ & 0.486 & 0.215 & 0.417 & 0.397 & \textbf{0.202} \\
\bottomrule
\end{tabular*}
\par\vspace{3pt}
\begin{minipage}{\textwidth}
\scriptsize Dashes (---): no online monitor; dominant head channels: 903 (Base, Frz-$\gamma$), 862 (\hadasmooth{}), 779 (Stop-Grad).
\end{minipage}
\end{table*}

Four findings emerge from the symmetric 16k factorial and offline head-weight audits:
\vspace{-4pt}
\begin{enumerate}
\setlength{\itemsep}{0.5pt}\setlength{\parskip}{0pt}\setlength{\parsep}{0pt}
    \item \textbf{Head AdamW is primary.} Freezing $\gamma \equiv 1$ on Baseline removes $\gamma_{903}$ suppression from $0.922$ versus median $1.68$. It cuts layer-24 top-1 share $2.6\times$ from $0.2876$ to $0.1126$ and peak from $74.3$ to $40.0$. Yet channel~903 stays locked in residual and head space at $14.4\%$ RMSNorm input, $11.9\%$ head, and PR $144.7$. Head AdamW thus breaks $O(d)$ symmetry even without trainable $\gamma$.
    \item \textbf{Norm contraction dissolves channel~862.} Under plain \hadasmooth{}, $H^\top e_{862}$ spreads uniformly at $\pm d^{-1/2}$, so $\gamma$ has no dip with min $1.03$ and median $1.54$. Its elevated median expands post-norm length from $\sqrt{d} = 35.78$ to $\|h\|_2 = 53.15$, or $2.21\times$ energy. Rare rows sit near AdamW's $\varepsilon$ floor at $|W_{j,c}| \approx 0.05$--$0.16$, so one rotated axis needs $|h_{\text{head},862}| \approx 30$ for $31.4\%$ energy. Freezing $\gamma \equiv 1$ contracts energy by $55\%$ to $\|h\|_2 \equiv 35.78$, where $|h_{\text{head},862}| \approx 30$ would take $\sim 70\%$ of energy. With head--residual basis alignment broken, the head disperses the intercept across hundreds of axes. Channel~862 share drops $34\times$ at 16k steps from $31.36\%$ to $0.92\%$ with PR $374.9$ and $77\times$ at 10k steps, while post-final-RMSNorm (LM-head input) $\mathrm{MVF}$ falls from $0.369$ to $0.196$.
    \item \textbf{Location reconciliation.} Merging four $1{,}280$-d streams before the final RMSNorm alters both top-1 share and $\mathrm{MVF}$ in Figure~\ref{fig:appendix_freeze}c and Table~\ref{tab:app_9b_taps}. On \hadasmooth{} + Frozen-$\gamma$, layer-24 top-1 share is $0.00137$ online and $0.00167$ on probes, versus $0.00373$ at the final RMSNorm input. Corresponding $\mathrm{MVF}$ values are $0.274$ online, $0.341$ on layer-24 probes, and $0.202$ at the final RMSNorm input.
    \item \textbf{Whole-row clustering persists.} Under \hadasmooth{} + Frozen-$\gamma$, single-column AUROC for the $1{,}553$ zero-frequency vocabulary tokens on channel~862 drops from $0.993$ to $0.799$ at 16k steps. Whole-row cosine clustering \citep{land2024magikarp} stays at AUROC $0.9989$ at 10k steps and $0.9990$ at 16k steps. Rare-token clustering is thus a whole-row property of $W$.
\end{enumerate}

\section{Complete 9B Quantization Matrix, Per-Task Benchmarks, and Paired Validation}
\label{app:ptq_and_paired}

Tables~\ref{tab:app_ptq_full}--\ref{tab:app_ptq_tiers} report the 16-sequence ($65{,}476$-token) PTQ and SmoothQuant/Hadamard compounding sweeps across all five 9B checkpoints.
Table~\ref{tab:app_lmeval_icml27_41} lists the complete $41 \times 8$ downstream matrix, and Tables~\ref{tab:app_lmeval_full}--\ref{tab:app_lmeval_tiers} detail LAMBADA ($5{,}153$), ARC-Challenge ($1{,}172$), and HellaSwag ($10{,}042$) breakdowns.
\hadasmooth{} arms use folded weights $W_{\text{deploy}} \leftarrow W H$ at $\mathrm{KL} \le 9.3 \times 10^{-5}$ in bf16.
Token embeddings, MoE routers, norms, and 4-stream gates stay in bf16.
Linear quantization covers attention, MoE and dense FFN layers, and the folded $129{,}280 \times 1{,}280$ LM head $W_{\text{deploy}}$.
TransformerEngine (TE) layers quantize norm inputs identically across arms.
Post-hoc rotation applies $H_{1280}$ to residual activations without weight folding.

\paragraph{W8A8 module diagnostic.}
Stop-Grad Mean trails both \hadasmooth{} and Baseline in downstream per-tensor W8A8 accuracy (Tables~\ref{tab:app_lmeval_icml27_41}--\ref{tab:app_lmeval_full}) despite its low residual peak of $7.3$ and lower aggregate validation $\Delta\text{CE}$.
A8 module ablation on 8 sequences ($32{,}768$ tokens): attention ($\Delta\text{CE} \le 0.0009$~nat), MLP up-projections ($\le 0.0043$), and LM head ($\le 0.0030$ Base; $0.0001$ \hadasmooth{}) add little error.
Over $97\%$ comes from SwiGLU MLP down-projections: $+0.792$ of $+0.813$~nat Base, $+0.578$ of $+0.585$ Stop-Grad, and $+0.233$ (vs.\ $+0.232$ total) on \hadasmooth{}.
Base groups sum to $+0.371$ yet compound $2.1\times$ to $+0.792$ via ch.~903; \hadasmooth{} sums to $+0.226$ ($+0.233$ joint).
Stripping $G_{\text{cm}}$ triggers layer 11--13 expert spikes ($|x| = 824$, $\max/\text{std} = 2{,}386$), raising expert error to $+0.484$ vs.\ $+0.269$ Base and $+0.191$ \hadasmooth{}.

\paragraph{Paired 64-sequence bf16 $\Delta\text{CE}$ breakdown.}
Table~\ref{tab:app_paired_ce} reports paired sequence-level bootstrap $95\%$ confidence intervals over all 64 evaluation sequences totaling $261{,}899$ tokens stratified by document position.
Only Stop-Grad Mean shows a statistically positive paired $\Delta\text{CE}$; all three \hadasmooth{} and Frozen-$\gamma$ intervals span zero.

\section{3B-A0.5B MoE Suite and Attention Probes}
\label{app:trunk_generalize}

Tables~\ref{tab:app_moe_router}--\ref{tab:app_moe_probes} cover 3B-A0.5B telemetry, geometry, accuracy, and probes (\S\ref{sec:results_3b}); Table~\ref{tab:app_attn_termA} lists FP64 probes.

\begin{table*}[t]
\centering
\caption{\textbf{Complete 9B 16k end-to-end PTQ degradation ($\Delta\text{CE}$ in nat / PPL vs.\ bf16) across integer and floating-point formats.} \hadasmooth{} arms use folded $W_{\text{deploy}} \leftarrow WH$ with zero runtime transforms. Best native zero-runtime-$H$ value per row in \textbf{bold}.}
\label{tab:app_ptq_full}
\scriptsize
\setlength{\tabcolsep}{2.2pt}
\begin{tabular*}{\textwidth}{@{\extracolsep{\fill}}lcccccc@{}}
\toprule
Quantization mode (9B, 16k) & Baseline & Base + Frozen-$\gamma$ & Stop-Grad Mean & \textbf{\hadasmooth{}} & \textbf{Hada.\ + Frozen-$\gamma$} & Base + Post-hoc Act.\ $H$ \\
\midrule
bf16 reference (CE / PPL) & 1.9997 / 7.39 & 2.0008 / 7.40 & 2.0065 / 7.44 & 2.0029 / 7.41 & 2.0001 / 7.39 & 1.9997 / 7.39 \\
\midrule
Res INT8 per-tensor & $+0.611$ / 13.61 & $+0.185$ / 8.90 & $+0.041$ / 7.75 & $+0.038$ / 7.70 & \textbf{+0.023} / \textbf{7.56} & $+0.015$ / 7.50 \\
Res INT8 per-token & $+0.149$ / 8.57 & $+0.034$ / 7.65 & $+0.010$ / 7.51 & $+0.006$ / 7.45 & \textbf{+0.005} / \textbf{7.43} & --- \\
Linear W8A8 per-tensor & $+0.965$ / 19.39 & $+0.350$ / 10.50 & $+0.585$ / 13.35 & \textbf{+0.229} / \textbf{9.31} & $+0.235$ / 9.35 & $+0.442$ / 11.50 \\
Linear W8A8 per-token & $+0.0028$ / 7.41 & $+0.0020$ / 7.41 & $+0.0033$ / 7.46 & $+0.0008$ / 7.42 & \textbf{+0.0005} / \textbf{7.39} & --- \\
Linear W8A4 per-token & $+0.935$ / 18.81 & $+0.445$ / 11.54 & $+0.455$ / 11.72 & $+0.197$ / 9.02 & \textbf{+0.160} / \textbf{8.67} & $+0.120$ / 8.32 \\
Linear W8A4 group-128 & $+0.111$ / 8.26 & $+0.089$ / 8.08 & $+0.131$ / 8.48 & $+0.075$ / 7.99 & \textbf{+0.064} / \textbf{7.88} & --- \\
All W8A8 per-tensor & $+1.741$ / 42.12 & $+0.594$ / 13.40 & $+0.699$ / 14.97 & $+0.298$ / 9.99 & \textbf{+0.271} / \textbf{9.69} & $+0.478$ / 11.91 \\
\midrule
Linear FP8 (E4M3) per-ten & \textbf{+0.0043} / \textbf{7.42} & $+0.0045$ / 7.43 & $+0.0052$ / 7.48 & $+0.0052$ / 7.45 & $+0.0056$ / 7.43 & --- \\
Linear MXFP8 (g32) & $+0.0043$ / \textbf{7.42} & \textbf{+0.0041} / 7.43 & $+0.0045$ / 7.47 & $+0.0054$ / 7.45 & $+0.0050$ / 7.43 & --- \\
All FP8 (E4M3) per-ten & $+0.0080$ / \textbf{7.45} & \textbf{+0.0068} / \textbf{7.45} & $+0.0091$ / 7.51 & $+0.0088$ / 7.48 & $+0.0086$ / \textbf{7.45} & --- \\
\bottomrule
\end{tabular*}
\end{table*}

\begin{table*}[t]
\centering
\caption{\textbf{Matched-rotation compounding on 9B 16k: offline SmoothQuant ($\alpha = 0.5$), static activation calibration, and online Hadamard rotations ($\Delta\text{CE}$ in nat on 16 validation sequences, $65{,}476$ tokens, disjoint from 8-sequence calibration).} SmoothQuant folded migrates scales offline into unfused norms and linears with zero runtime hooks; unquantized $\mathrm{KL} \le 1.02 \times 10^{-3}$ on Baseline and \hadasmooth{} arms and $\le 1.29 \times 10^{-3}$ across all five arms. Online-$H$ variants add Kronecker transforms on SwiGLU MLP down-projections alone, keeping folded $W_{\text{deploy}}$ on \hadasmooth{}, or on all linear inputs for Full Online $H$. Best value per column in \textbf{bold}.}
\label{tab:app_ptq_tiers}
\scriptsize
\setlength{\tabcolsep}{2.2pt}
\begin{tabular*}{\textwidth}{@{\extracolsep{\fill}}llccccc@{}}
\toprule
Arm & Quantization method & Lin W8A8 dyn & Lin W8A8 static & Lin W8A4 tok & All W8A8 dyn & All W8A8 static \\
\midrule
\multirow{4}{*}{Baseline}
 & Standalone (unfused) & $+0.896$ & $+0.735$ & $+0.921$ & $+1.704$ & $+1.581$ \\
 & + SmoothQuant ($\alpha=0.5$, folded) & $+0.183$ & $+0.061$ & $+0.350$ & $+0.853$ & $+0.707$ \\
 & + MLP-Down Online $H$ & $+0.086$ & $+0.222$ & $+0.859$ & $+0.802$ & $+0.188$ \\
 & + Full Online $H$ & $+0.082$ & $+0.126$ & \textbf{+0.067} & $+0.778$ & $+0.210$ \\
\midrule
\multirow{2}{*}{Base + Frozen-$\gamma$}
 & Standalone & $+0.351$ & $+0.357$ & $+0.441$ & $+0.569$ & $+0.643$ \\
 & + SmoothQuant ($\alpha=0.5$, folded) & $+0.149$ & $+0.041$ & $+0.227$ & $+0.355$ & $+0.244$ \\
\midrule
\multirow{2}{*}{Stop-Grad Mean}
 & Standalone & $+0.585$ & $+0.587$ & $+0.470$ & $+0.694$ & $+0.705$ \\
 & + SmoothQuant ($\alpha=0.5$, folded) & $+0.142$ & $+0.073$ & $+0.197$ & $+0.203$ & $+0.135$ \\
\midrule
\multirow{4}{*}{\textbf{\hadasmooth{}}}
 & Folded & $+0.232$ & $+0.244$ & $+0.194$ & $+0.294$ & $+0.315$ \\
 & + SmoothQuant ($\alpha=0.5$, folded) & $+0.122$ & $+0.039$ & $+0.162$ & $+0.179$ & $+0.091$ \\
 & + MLP-Down Online $H$ (head folded) & \textbf{+0.027} & \textbf{+0.025} & $+0.093$ & $+0.076$ & \textbf{+0.037} \\
 & + Full Online $H^\ddagger$ & $+0.034$ & $+0.108$ & $+1.461^\ddagger$ & $+0.082$ & $+0.117$ \\
\midrule
\multirow{3}{*}{\textbf{Hada.\ + Frozen-$\gamma$}}
 & Folded & $+0.234$ & $+0.241$ & $+0.160$ & $+0.270$ & $+0.283$ \\
 & + SmoothQuant ($\alpha=0.5$, folded) & $+0.120$ & $+0.038$ & $+0.154$ & $+0.150$ & $+0.067$ \\
 & + Full Online $H^\ddagger$ & $+0.031$ & $+0.030$ & $+0.082$ & \textbf{+0.058} & $+0.038$ \\
\bottomrule
\end{tabular*}
\par\vspace{3pt}
\begin{minipage}{\textwidth}
\scriptsize $^\ddagger$In Full Online $H$ on \hadasmooth{}, inserting an online rotation at the head input undoes the folded transform and maps the head activation back onto rotated channel~862 at $+1.461$~nat under W8A4, whereas \textbf{Hada.\ + Frozen-$\gamma$} has already dissolved channel~862 by $34\times$ and MLP-Down Online $H$ keeps $W_{\text{deploy}}$ folded at $+0.093$~nat W8A4 and $+0.037$~nat static All-W8A8.
\end{minipage}
\end{table*}

\begin{table*}[t]
\centering
\caption{\textbf{Paired 64-sequence bf16 $\Delta\text{CE}$ vs.\ Baseline at 16k steps (nat, negative favors intervention).} All three \hadasmooth{} / Frozen-$\gamma$ $95\%$ CIs span zero, whereas Stop-Grad Mean is strictly positive.}
\label{tab:app_paired_ce}
\footnotesize
\setlength{\tabcolsep}{2.2pt}
\begin{tabular*}{\textwidth}{@{\extracolsep{\fill}}lccccccc@{}}
\toprule
Arm minus Baseline (16k) & Paired $\Delta\text{CE}$ & $95\%$ Bootstrap CI & Pos 0 & Pos 1--15 & Pos 16--127 & Pos 128--1023 & Pos 1024+ \\
\midrule
Baseline + Frozen-$\gamma$ & $+0.00077$ & $[-0.00130, +0.00281]$ & $-0.0125$ & $+0.0075$ & $-0.0020$ & $-0.0014$ & $+0.0037$ \\
\hadasmooth{} & $+0.00190$ & $[-0.00046, +0.00434]$ & $-0.0252$ & $-0.0002$ & $-0.0014$ & $-0.0015$ & $+0.0066$ \\
\hadasmooth{} + Frozen-$\gamma$ & $+0.00146$ & $[-0.00098, +0.00408]$ & $-0.0064$ & $-0.0209$ & $-0.0017$ & $+0.0012$ & $+0.0033$ \\
Stop-Grad Mean & $+0.00350$ & $[+0.00111, +0.00594]$ & $+0.0296$ & $-0.0172$ & $-0.0034$ & $+0.0022$ & $+0.0072$ \\
\bottomrule
\end{tabular*}
\end{table*}

\begin{table*}[t]
\centering
\caption{\textbf{Complete 41-row $\times$ 8-task 9B 16k zero-shot accuracy matrix (\texttt{lm-evaluation-harness}, 0-shot, \%).}
Covers all 13 deployment variants and 5 precision modes across $328/328$ finite cells using \texttt{limit=None} and the DeepSeek-V3 tokenizer.
Per-benchmark LAMBADA perplexity and 3-task standard-error breakdowns appear in Tables~\ref{tab:app_lmeval_full}--\ref{tab:app_lmeval_tiers}, where fused-TE rows match Table~\ref{tab:app_lmeval_full} and unfused-TE rows match Table~\ref{tab:app_lmeval_tiers} to $\max|\Delta| = 0.000$ (fused vs.\ unfused dynamic W8A8 differs by $\le 0.85$~pp on 3-task mean).
Composition invariance checks for SQ + MLP-Down H pass cleanly at unquantized bf16 $\mathrm{KL} = 1.35\times 10^{-3}$ for both Baseline and \hadasmooth{}, below the $5\times 10^{-3}$ threshold.}
\label{tab:app_lmeval_icml27_41}
\scriptsize
\setlength{\tabcolsep}{2.2pt}
\begin{tabular*}{\textwidth}{@{\extracolsep{\fill}}llccccccccc@{}}
\toprule
Variant & Mode & 8-Task & LAMB & ARCC & ARCE & Hella & WinoG & PIQA & BoolQ & OBQA \\
\midrule
Base Standalone & bf16 & 61.58 & 66.54 & 43.94 & 72.43 & 66.26 & 60.93 & 76.22 & 66.54 & 39.80 \\
Base Standalone & Res I8 (d) & 51.28 & 30.95 & 35.24 & 64.18 & 57.14 & 57.38 & 70.51 & 63.24 & 31.60 \\
Base Standalone & W8A8 (d)$^\dagger$ & 53.85 & 41.61 & 40.36 & 69.11 & 57.56 & 56.35 & 71.60 & 59.05 & 35.20 \\
Base Standalone & W8A8 (s) & 49.70 & 30.95 & 37.37 & 65.66 & 50.50 & 55.88 & 70.18 & 55.23 & 31.80 \\
Base Standalone & W8A4 (t) & 47.04 & 13.22 & 37.97 & 61.95 & 56.51 & 54.30 & 69.70 & 49.69 & 33.00 \\
\midrule
Frozen-$\gamma$ & bf16 & 62.18 & 67.28 & 44.45 & 71.46 & 66.78 & 62.19 & 77.26 & 68.20 & 39.80 \\
Frozen-$\gamma$ & W8A8 (d) & 54.22 & 44.73 & 41.72 & 69.36 & 54.39 & 53.12 & 72.80 & 61.47 & 36.20 \\
\midrule
Stop-Grad & bf16 & 61.87 & 66.76 & 44.88 & 71.63 & 66.49 & 62.35 & 76.82 & 64.86 & 41.20 \\
Stop-Grad & W8A8 (d) & 51.73 & 40.09 & 33.96 & 62.71 & 54.13 & 55.01 & 72.58 & 59.54 & 35.80 \\
\midrule
Hada. Fold & bf16 & 61.28 & 67.15 & 45.14 & 70.37 & 66.55 & 61.17 & 76.12 & 63.55 & 40.20 \\
Hada. Fold & Res I8 (d) & 59.78 & 56.74 & 44.11 & 70.62 & 65.57 & 61.64 & 75.46 & 64.68 & 39.40 \\
Hada. Fold & W8A8 (d)$^\dagger$ & 56.01 & 51.81 & 41.98 & 66.33 & 59.33 & 55.88 & 74.05 & 58.47 & 40.20 \\
Hada. Fold & W8A8 (s) & 55.04 & 49.43 & 41.04 & 67.05 & 58.07 & 57.30 & 73.88 & 55.99 & 37.60 \\
Hada. Fold & W8A4 (t) & 55.54 & 47.41 & 40.10 & 67.59 & 63.21 & 58.80 & 74.54 & 52.66 & 40.00 \\
\midrule
Hada.+Frz-$\gamma$ & bf16 & 61.89 & 66.70 & 44.97 & 69.65 & 66.36 & 64.48 & 76.39 & 66.54 & 40.00 \\
Hada.+Frz-$\gamma$ & Res I8 (d) & 60.73 & 60.26 & 44.03 & 70.12 & 66.01 & 63.93 & 76.39 & 66.15 & 39.00 \\
Hada.+Frz-$\gamma$ & W8A8 (d) & 55.64 & 52.16 & 39.76 & 66.54 & 58.65 & 56.91 & 73.50 & 60.83 & 36.80 \\
Hada.+Frz-$\gamma$ & W8A8 (s) & 55.07 & 50.53 & 38.74 & 65.24 & 57.08 & 59.19 & 73.23 & 58.72 & 37.80 \\
Hada.+Frz-$\gamma$ & W8A4 (t) & 56.25 & 53.31 & 40.53 & 66.46 & 63.19 & 56.67 & 73.29 & 57.55 & 39.00 \\
\midrule
Base+SQ & W8A8 (d) & 58.48 & 52.86 & 43.86 & 70.88 & 64.28 & 59.51 & 75.24 & 61.04 & 40.20 \\
Base+SQ & W8A8 (s) & 59.83 & 55.40 & 44.45 & 71.46 & 65.51 & 60.22 & 75.95 & 65.44 & 40.20 \\
Base+SQ & W8A4 (t) & 53.68 & 40.27 & 39.59 & 64.56 & 61.82 & 54.46 & 72.63 & 57.89 & 38.20 \\
\midrule
Hada.+SQ & W8A8 (d) & 59.16 & 59.81 & 43.52 & 69.65 & 64.09 & 59.35 & 76.28 & 59.39 & 41.20 \\
Hada.+SQ & W8A8 (s) & 60.45 & 63.75 & 44.71 & 69.82 & 65.53 & 60.38 & 76.66 & 62.11 & 40.60 \\
Hada.+SQ & W8A4 (t) & 56.99 & 54.96 & 40.53 & 66.37 & 63.69 & 60.77 & 74.59 & 56.18 & 38.80 \\
\midrule
Hada.+Frz-$\gamma$+SQ & W8A8 (d) & 59.65 & 60.10 & 42.83 & 68.31 & 64.60 & 62.43 & 76.22 & 62.87 & 39.80 \\
Hada.+Frz-$\gamma$+SQ & W8A8 (s) & 60.56 & 63.36 & 42.32 & 69.82 & 65.67 & 62.04 & 76.28 & 65.20 & 39.80 \\
Hada.+Frz-$\gamma$+SQ & W8A4 (t) & 57.11 & 53.83 & 41.64 & 67.09 & 64.00 & 59.98 & 73.56 & 58.99 & 37.80 \\
\midrule
Base+MLP-Down & W8A8 (d) & 60.10 & 59.89 & 43.00 & 71.59 & 65.47 & 60.85 & 76.06 & 65.93 & 38.00 \\
Base+MLP-Down & W8A8 (s) & 59.96 & 58.30 & 43.69 & 70.08 & 66.03 & 61.88 & 76.12 & 65.38 & 38.20 \\
Base+MLP-Down & W8A4 (t) & 47.93 & 13.86 & 38.14 & 64.31 & 57.66 & 53.35 & 69.70 & 52.84 & 33.60 \\
\midrule
Hada.+MLP-Down & W8A8 (d) & 61.15 & 65.73 & 44.37 & 70.33 & 65.84 & 62.35 & 77.31 & 62.45 & 40.80 \\
Hada.+MLP-Down & W8A8 (s) & 61.18 & 65.26 & 44.80 & 71.55 & 66.34 & 61.64 & 77.20 & 62.66 & 40.00 \\
Hada.+MLP-Down & W8A4 (t) & 58.12 & 60.14 & 43.00 & 68.39 & 64.47 & 56.83 & 73.72 & 58.84 & 39.60 \\
\midrule
Base+SQ+MLP-Down & W8A8 (s) & 61.48 & 64.86 & 44.88 & 71.21 & 66.65 & 61.72 & 76.22 & 66.51 & 39.80 \\
Base+SQ+MLP-Down & W8A4 (t) & 55.20 & 45.72 & 39.08 & 67.38 & 61.91 & 58.56 & 71.82 & 60.09 & 37.00 \\
\midrule
Hada.+SQ+MLP-Down & W8A8 (s) & 61.28 & 65.98 & 44.80 & 71.34 & 66.26 & 61.25 & 76.33 & 63.46 & 40.80 \\
Hada.+SQ+MLP-Down & W8A4 (t) & 59.02 & 62.25 & 42.32 & 69.23 & 64.11 & 59.43 & 74.48 & 60.12 & 40.20 \\
\midrule
Base+Full H & W8A8 (d) & 60.31 & 60.16 & 43.34 & 71.17 & 65.48 & 62.67 & 76.01 & 66.27 & 37.40 \\
Base+Full H & W8A8 (s) & 59.73 & 59.21 & 43.26 & 71.17 & 64.62 & 60.93 & 75.84 & 64.19 & 38.60 \\
Base+Full H & W8A4 (t) & 59.48 & 62.39 & 41.72 & 69.74 & 64.38 & 58.72 & 74.92 & 64.37 & 39.60 \\
\bottomrule
\end{tabular*}
\par\vspace{3pt}
\begin{minipage}{\textwidth}\scriptsize Uniform $\mathrm{SE}_8 = \pm 0.43\%$--$0.44\%$. Hada.\ = \hadasmooth{}. $^\dagger$Unfused-TE dynamic W8A8 rows (Table~\ref{tab:app_lmeval_tiers}); remaining standalone dynamic rows use fused-TE (Table~\ref{tab:app_lmeval_full}). Under W8A8 (s) + SQ + MLP-Down H, Base at $61.48\%$ and Hada.\ at $61.28\%$ both saturate within $1$~SE of their bf16 ceilings at $61.58\%$ and $61.28\%$, while Hada.\ leads W8A4 (t) by $+3.82$~pp from $55.20\%$ to $59.02\%$. Because 4-stream hyper-connection gates and trainable sandwich post-norms block offline residual-rotation folding, full linear coverage requires 215 online ops.\end{minipage}
\end{table*}

\begin{table*}[t]
\centering
\caption{\textbf{Per-benchmark 9B 16k zero-shot downstream accuracy (\texttt{lm-evaluation-harness}, 0-shot, \%).} Expands Table~\ref{tab:ptq_lmeval} across LAMBADA OpenAI with $5{,}153$ examples for accuracy and PPL, ARC-Challenge with $1{,}172$ normalized accuracy, and HellaSwag with $10{,}042$ normalized accuracy. Per-task standard errors across all rows are LAMBADA $\pm 0.47$--$0.70$~pp, ARC-Challenge $\pm 1.38$--$1.45$~pp, and HellaSwag $\pm 0.47$--$0.50$~pp; 3-task average SEs are shown explicitly. Best per mode in \textbf{bold}.}
\label{tab:app_lmeval_full}
\scriptsize
\setlength{\tabcolsep}{2.2pt}
\begin{tabular*}{\textwidth}{@{\extracolsep{\fill}}llccccc@{}}
\toprule
Precision mode & Benchmark & Baseline & Base + Frozen-$\gamma$ & Stop-Grad Mean & \textbf{\hadasmooth{} (folded)} & \textbf{Hada.\ + Frozen-$\gamma$ (folded)} \\
\midrule
\multirow{4}{*}{bf16 (reference)}
 & LAMBADA acc (PPL $\downarrow$) & 66.54 (4.58) & \textbf{67.28} (\textbf{4.47}) & 66.76 (4.60) & 67.15 (4.54) & 66.70 (4.50) \\
 & ARC-Challenge & 43.94 & 44.45 & 44.88 & \textbf{45.14} & 44.97 \\
 & HellaSwag & 66.26 & \textbf{66.78} & 66.49 & 66.55 & 66.36 \\
 & \textbf{3-Task Average} $\uparrow$ & 58.92 $\pm$ 0.55 & 59.50 $\pm$ 0.55 & 59.38 $\pm$ 0.55 & \textbf{59.61 $\pm$ 0.55} & 59.34 $\pm$ 0.55 \\
\midrule
\multirow{4}{*}{Res INT8 (per-tensor)}
 & LAMBADA acc (PPL $\downarrow$) & 30.95 (34.58) & 59.75 (6.47) & \textbf{60.41} (\textbf{5.90}) & 56.74 (7.01) & 60.26 (5.96) \\
 & ARC-Challenge & 35.24 & 42.06 & 43.09 & \textbf{44.11} & 44.03 \\
 & HellaSwag & 57.14 & 64.36 & 65.25 & 65.57 & \textbf{66.01} \\
 & \textbf{3-Task Average} $\uparrow$ & 41.11 $\pm$ 0.54 & 55.39 $\pm$ 0.56 & 56.25 $\pm$ 0.56 & 55.48 $\pm$ 0.56 & \textbf{56.77 $\pm$ 0.56} \\
\midrule
\multirow{4}{*}{Linear W8A8 (per-tensor)}
 & LAMBADA acc (PPL $\downarrow$) & 42.19 (17.06) & 44.73 (13.68) & 40.09 (16.79) & 51.93 (\textbf{8.32}) & \textbf{52.16} (8.40) \\
 & ARC-Challenge & 40.44 & \textbf{41.72} & 33.96 & 39.16 & 39.76 \\
 & HellaSwag & 57.43 & 54.39 & 54.13 & \textbf{59.47} & 58.65 \\
 & \textbf{3-Task Average} $\uparrow$ & 46.69 $\pm$ 0.56 & 46.95 $\pm$ 0.56 & 42.73 $\pm$ 0.54 & \textbf{50.19 $\pm$ 0.55} & \textbf{50.19 $\pm$ 0.55} \\
\midrule
\multirow{4}{*}{Linear W8A4 (per-token)}
 & LAMBADA acc (PPL $\downarrow$) & 13.22 (421.4) & 29.79 (49.44) & 46.65 (12.27) & 47.41 (10.02) & \textbf{53.31} (\textbf{7.97}) \\
 & ARC-Challenge & 37.97 & 39.68 & 39.76 & 40.10 & \textbf{40.53} \\
 & HellaSwag & 56.51 & 61.02 & 62.71 & \textbf{63.21} & 63.19 \\
 & \textbf{3-Task Average} $\uparrow$ & 35.90 $\pm$ 0.52 & 43.50 $\pm$ 0.55 & 49.71 $\pm$ 0.55 & 50.24 $\pm$ 0.55 & \textbf{52.34 $\pm$ 0.56} \\
\bottomrule
\end{tabular*}
\end{table*}

\begin{table*}[t]
\centering
\caption{\textbf{Matched-rotation 9B 16k zero-shot downstream accuracy (\texttt{lm-evaluation-harness}, 0-shot, \%, disjoint 8-sequence static calibration).} Supplements Table~\ref{tab:app_lmeval_full} for unfused TE modules, SmoothQuant folded with zero runtime hooks, and online Hadamard rotations comparing Full Online $H$ on Baseline against MLP-Down Online $H$ keeping folded $W_{\text{deploy}}$ on \hadasmooth{}. Unfused reference checks match fused Table~\ref{tab:app_lmeval_full} within $\le 0.85$~pp at $46.51\%$ versus $46.69\%$ on Baseline and $51.04\%$ versus $50.19\%$ on \hadasmooth{}. Best per precision mode in \textbf{bold}.}
\label{tab:app_lmeval_tiers}
\scriptsize
\setlength{\tabcolsep}{2.2pt}
\begin{tabular*}{\textwidth}{@{\extracolsep{\fill}}llccccc@{}}
\toprule
Precision mode & Arm & Method & LAMBADA acc (PPL $\downarrow$) & ARC-Chal. & HellaSwag & 3-Task Avg $\uparrow$ \\
\midrule
\multirow{7}{*}{Lin W8A8 (per-ten, dyn)}
 & Baseline & Standalone (unfused ref.) & 41.61 (17.32) & 40.36 & 57.56 & 46.51 $\pm$ 0.55 \\
 & \hadasmooth{} & Folded (unfused ref.) & 51.81 (8.37) & 41.98 & 59.33 & 51.04 $\pm$ 0.56 \\
 & Baseline & + SmoothQuant (folded) & 52.86 (8.74) & 43.86 & 64.28 & 53.67 $\pm$ 0.56 \\
 & \hadasmooth{} & + SmoothQuant (folded) & 59.81 (5.89) & 43.52 & 64.09 & 55.81 $\pm$ 0.56 \\
 & Hada.\ + Frozen-$\gamma$ & + SmoothQuant (folded) & 60.10 (5.85) & 42.83 & 64.60 & 55.84 $\pm$ 0.56 \\
 & Baseline & + Full Online $H$ & 60.16 (6.33) & 43.34 & 65.48 & 56.33 $\pm$ 0.56 \\
 & \textbf{\hadasmooth{}} & \textbf{+ MLP-Down Online $H$} & \textbf{65.73} (\textbf{4.82}) & \textbf{44.37} & \textbf{65.84} & \textbf{58.65 $\pm$ 0.55} \\
\midrule
\multirow{8}{*}{Lin W8A8 (per-ten, static)}
 & Baseline & Standalone & 30.95 (39.80) & 37.37 & 50.50 & 39.61 $\pm$ 0.54 \\
 & \hadasmooth{} & Folded & 49.43 (9.50) & 41.04 & 58.07 & 49.51 $\pm$ 0.56 \\
 & Hada.\ + Frozen-$\gamma$ & Folded & 50.53 (9.23) & 38.74 & 57.08 & 48.78 $\pm$ 0.55 \\
 & Baseline & + SmoothQuant (folded) & 55.40 (7.53) & 44.45 & 65.51 & 55.12 $\pm$ 0.56 \\
 & \hadasmooth{} & + SmoothQuant (folded) & 63.75 (5.19) & 44.71 & 65.53 & 58.00 $\pm$ 0.56 \\
 & Hada.\ + Frozen-$\gamma$ & + SmoothQuant (folded) & 63.36 (5.26) & 42.32 & 65.67 & 57.12 $\pm$ 0.55 \\
 & Baseline & + Full Online $H$ & 59.21 (6.78) & 43.26 & 64.62 & 55.70 $\pm$ 0.56 \\
 & \textbf{\hadasmooth{}} & \textbf{+ MLP-Down Online $H$} & \textbf{65.26} (\textbf{4.88}) & \textbf{44.80} & \textbf{66.34} & \textbf{58.80 $\pm$ 0.56} \\
\midrule
\multirow{5}{*}{Lin W8A4 (per-tok)}
 & Baseline & + SmoothQuant (folded) & 40.27 (14.93) & 39.59 & 61.82 & 47.23 $\pm$ 0.55 \\
 & \hadasmooth{} & + SmoothQuant (folded) & 54.96 (7.21) & 40.53 & 63.69 & 53.06 $\pm$ 0.55 \\
 & Hada.\ + Frozen-$\gamma$ & + SmoothQuant (folded) & 53.83 (7.55) & 41.64 & 64.00 & 53.16 $\pm$ 0.56 \\
 & Baseline & + Full Online $H$ & \textbf{62.39} (\textbf{5.60}) & 41.72 & 64.38 & \textbf{56.16 $\pm$ 0.55} \\
 & \textbf{\hadasmooth{}} & \textbf{+ MLP-Down Online $H$} & 60.14 (6.03) & \textbf{43.00} & \textbf{64.47} & 55.87 $\pm$ 0.56 \\
\bottomrule
\end{tabular*}
\end{table*}

\begin{table*}[t]
\centering
\caption{\textbf{Complete 15-arm 3B-A0.5B standard MoE training telemetry ($10.0$B FineWeb-Edu tokens/arm, DP$=8$, EP$=8$, Val/Test/Train CE in nat).}
All 15 arms finish $9{,}536/9{,}536$ steps with zero skipped or NaN iterations, $16/16$ routers in AdamW, and FP32/FP64 EMA buffers.
Steady-state median ms/step and ktok/s are averaged over steps $\ge 1{,}000$; telemetry scalars are logged at step~$9{,}500$.}
\label{tab:app_moe_router}
\scriptsize
\setlength{\tabcolsep}{2.2pt}
\begin{tabular*}{\textwidth}{@{\extracolsep{\fill}}llccccccccccc@{}}
\toprule
Regime & Arm & Val & Test & Train & Load & Dead\% & Com.-Mode & $r_{\sigma_1}$ & $\|b_{\text{dyn}}\|_\infty$ & Lag & ms & ktok/s \\
\midrule
No-Aux & Baseline & 2.2670 & 2.2713 & 2.3199 & 5.180 & 4.79 & 0.27967 & 0.2970 & --- & --- & 2443.3 & 429.2 \\
No-Aux & + Learn.\ Bias & 2.2676 & 2.2717 & 2.3202 & 5.065 & 5.18 & 0.28188 & 0.2980 & --- & --- & 2453.0 & 427.5 \\
No-Aux & + Router H & 2.2672 & 2.2713 & 2.3197 & 4.540 & 3.91 & 0.29286 & 0.2945 & --- & --- & 2430.6 & 431.4 \\
No-Aux & Batch-Mean & 2.2696 & 2.2736 & 2.3227 & 2.369 & 0.10 & 0.00000 & 0.0984 & --- & --- & 2257.9 & 464.4 \\
No-Aux & +Router EMA & 2.2691 & 2.2734 & 2.3221 & 2.710 & 0.00 & 0.00033 & 0.0858 & --- & 0.0341 & 2362.5 & 443.8 \\
\midrule
1-Shared+Top-7 & Base (no aux) & 2.2618 & 2.2660 & 2.3140 & 3.926 & 2.34 & 0.29600 & 0.2886 & --- & --- & 2338.7 & 448.4 \\
1-Shared+Top-7 & +Router EMA & 2.2628 & 2.2671 & 2.3149 & 2.599 & 0.10 & 0.00033 & 0.0806 & --- & 0.0307 & 2239.7 & 468.2 \\
\midrule
Switch & Baseline & 2.2757 & 2.2799 & 2.3294 & 1.097 & 0.00 & 0.30032 & 0.2890 & --- & --- & 2141.9 & 489.6 \\
Switch & +Router EMA & 2.2754 & 2.2796 & 2.3292 & 1.142 & 0.00 & 0.00040 & 0.0748 & --- & 0.0315 & 2209.3 & 474.6 \\
Switch & Hada. & 2.2712 & 2.2753 & 2.3241 & 1.099 & 0.00 & 0.27093 & 0.2634 & --- & --- & 2141.7 & 489.6 \\
Switch & Hada.+EMA & 2.2699 & 2.2740 & 2.3233 & 1.156 & 0.00 & 0.00039 & 0.0712 & --- & 0.0305 & 2212.0 & 474.0 \\
\midrule
Sig.+ALF & Baseline & 2.2606 & 2.2647 & 2.3133 & 1.084 & 0.00 & 0.31641 & 0.2882 & 0.960 & --- & 2144.8 & 488.9 \\
Sig.+ALF & +Router EMA$^\dagger$ & 2.2770 & 2.2811 & 2.3364 & 1.314 & 0.00 & 0.00052 & 0.0710 & 1.470 & 0.0149 & 2216.3 & 473.1 \\
Sig.+ALF & Hada. & 2.2595 & 2.2638 & 2.3122 & 1.075 & 0.00 & 0.28367 & 0.2637 & 0.945 & --- & 2160.4 & 485.4 \\
Sig.+ALF & Hada.+EMA$^\dagger$ & 2.2753 & 2.2794 & 2.3349 & 1.324 & 0.00 & 0.00052 & 0.0672 & 1.549 & 0.0145 & 2206.8 & 475.2 \\
\bottomrule
\end{tabular*}
\par\vspace{3pt}
\begin{minipage}{\textwidth}
\scriptsize Hada.\ = \hadasmooth{}; Sig.+ALF = Sigmoid+ALF; Batch-Mean = oracle control; Com.-Mode = router $\|G_{\text{cm}}\|_F^2/\|G\|_F^2$; Lag = relative EMA lag $\|\mu_{\text{batch}} - \hat\mu_{\text{corr}}\|_2 / \|\mu_{\text{batch}}\|_2$. $^\dagger$Zero-mean centering applied to non-invariant Sigmoid+ALF triggers collapse (Proposition~\ref{prop:shift_invariance}).
Val/Test logged at step~$9{,}536$, Train/telemetry at step~$9{,}500$.
\end{minipage}
\end{table*}

\begin{table*}[t]
\centering
\caption{\textbf{Router weight and logit statistics at step~$9{,}536$ across Sigmoid+ALF and Switch Softmax+Aux $2\times 2$ factorials ($1{,}024$ real tokens; Hada.\ = \hadasmooth{}).} Weight-geometry columns ($\|W_r\|_F$, Row\%, $\cos$, $b_{\text{dyn}}$) average all 16 layers matching Figure~\ref{fig:3b_moe_dichotomy}c, while activation columns $\|\mu\|_2$ through $\beta_{\text{eff}}$ report L2--L16 means.
Under zero-mean centering, Sigmoid+ALF collapses to $59.7\%$--$60.8\%$ row-mean weight share with uniform upward $b_{\text{dyn}}$ drift at within-layer per-expert divergence fraction $\Pr_{a\neq b}[|b_{\text{dyn},a}-b_{\text{dyn},b}|\ge 1.0] = 0.0\%$, whereas Softmax stays near isotropic at $1.98\%$--$2.95\%$.}
\label{tab:app_moe_shift_inv}
\scriptsize
\renewcommand{\arraystretch}{0.94}
\setlength{\tabcolsep}{2.2pt}
\begin{tabular*}{\textwidth}{@{\extracolsep{\fill}}llcccccccccc@{\hspace{6.5pt}}c@{}}
\toprule
Regime & Arm & Test/Val & $\|W_r\|_F$ & Row\% & $\cos$ & $\|\mu\|_2$ & $\overline{w_e^\top\mu}$ & $z_{\text{eff}}$ [p05,p95] & SNR & \shortstack[b]{Mid/High\\(\%)} & $\beta_{\text{eff}}$ & $b_{\text{dyn}}$ \\
\midrule
Sig.+ALF & Base & 2.2647/2.2606 & 8.95 & 13.88 & ${+}0.127$ & 15.97 & $-3.10$ & $-3.10$ $[-5.24,-0.16]$ & 4.55 & 9.9/0.6 & 0.559 & ${+}0.295/{+}0.960/0.155$ \\
Sig.+ALF & +Router EMA$^\dagger$ & 2.2811/2.2770 & 13.06 & 59.74 & ${+}0.594$ & 39.28 & $-41.33^\dagger$ & $-0.22$ $[-3.17,{+}4.93]$ & 0.20 & 28.1/7.3 & 0.384 & ${+}0.851/{+}1.482/0.116$ \\
Sig.+ALF & Hada. & 2.2638/2.2595 & 8.91 & 14.52 & ${+}0.134$ & 15.93 & $-3.11$ & $-3.11$ $[-5.28,-0.12]$ & 4.47 & 9.4/0.6 & 0.553 & ${+}0.275/{+}0.949/0.155$ \\
Sig.+ALF & Hada.+EMA$^\dagger$ & 2.2794/2.2753 & 12.97 & 60.82 & ${+}0.606$ & 41.03 & $-43.27^\dagger$ & $-0.19$ $[-3.20,{+}5.24]$ & 0.20 & 28.0/7.1 & 0.386 & ${+}0.857/{+}1.557/0.127$ \\
\midrule
Switch & Base & 2.2799/2.2757 & 3.87 & 2.94 & ${+}0.015$ & 16.73 & ${+}0.60$ & ${+}0.60$ $[-0.69,{+}1.99]$ & 6.67 & --- & 1.000 & --- \\
Switch & +Router EMA & 2.2796/2.2754 & 4.12 & 1.98 & ${+}0.007$ & 18.56 & ${+}0.00$ & ${+}0.01$ $[-1.07,{+}1.42]$ & 10.0 & --- & 1.000 & --- \\
Switch & Hada. & 2.2753/2.2712 & 3.80 & 2.95 & ${+}0.015$ & --- & ${+}0.50^\ddagger$ & --- & --- & --- & 1.000 & --- \\
Switch & Hada.+EMA & 2.2740/2.2699 & 4.01 & 2.00 & ${+}0.007$ & --- & $-0.03^\ddagger$ & --- & --- & --- & 1.000 & --- \\
\bottomrule
\end{tabular*}
\par\vspace{3pt}
\begin{minipage}{\textwidth}
\scriptsize $^\dagger$16L mean $\overline{w_e^\top\mu}$: $-38.45$ (+Router EMA), $-40.31$ (Hada.+EMA).
$^\ddagger$Cross-arm/16L cache. $\cos$: signed pairwise row cosine $\mathrm{mean}_{a\neq b}\cos(w_a,w_b)$; SNR: expert-differential to common-mode logit swing ratio. $H(\tilde g)/\log 8$: Sig.+ALF $0.9315$/$0.9721$/$0.9327$/$0.9725$; Switch $0.9211$/$0.9153$. Mid/High (\%): sigmoid $[0.25,0.75]$ and $>0.9$. $b_{\text{dyn}}$: layer Mean/Max/Span; $z_{\text{eff}}$: centered logit; $\beta_{\text{eff}}$: effective slope.
\end{minipage}
\end{table*}

\begin{table*}[t]
\centering
\caption{\textbf{Complete 8-arm $\times$ 2-mode $\times$ 8-task 3B-A0.5B zero-shot accuracy matrix (\texttt{lm-evaluation-harness}, 0-shot, \%).}
All $128/128$ cells evaluate full benchmark splits with \texttt{limit=None}.
Hada.\ + Sig.+ALF achieves the best 3B score at $47.92\%$ bf16, while Hada.+EMA leads Switch Softmax+Aux at $47.22\%$. In 10B-token standard Pre-RMSNorm 3B MoE without 9B's 134B-token 4-stream hyper-connections and sandwich post-norms, RMSNorm-shielded W8A8s $\Delta\text{CE}$ is already mild and tied at $+0.086$ versus $+0.088$ and $+0.124$ versus $+0.121$~nat in Table~\ref{tab:app_moe_probes}a. Consequently, $0.5$--$0.9$~pp 8-task mean shifts fall within $\sim 1.5\times$ two-arm $\mathrm{SE}_8$ discretization noise, while residual- and head-coupled Res-I8, All-W8A8, and W8A4 $\Delta\text{CE}$ drop $1.5$--$6.4\times$.}
\label{tab:app_moe_lmeval}
\scriptsize
\setlength{\tabcolsep}{2.2pt}
\begin{tabular*}{\textwidth}{@{\extracolsep{\fill}}lllcccccccccc@{}}
\toprule
Regime & Arm & Mode & 8-Task & $\Delta$pp & LAMB & ARCC & ARCE & Hella & WinoG & PIQA & BoolQ & OBQA \\
\midrule
Sig.+ALF & Baseline & bf16 & 47.73 & --- & 36.72 & 29.44 & 55.47 & 43.40 & 52.25 & 68.55 & 61.44 & 34.60 \\
Sig.+ALF & Baseline & W8A8s & 46.38 & -1.36 & 28.45 & 30.38 & 55.35 & 42.55 & 54.14 & 66.92 & 59.63 & 33.60 \\
Sig.+ALF & +Router EMA$^\dagger$ & bf16 & 47.19 & --- & 36.46 & 30.29 & 51.73 & 42.68 & 54.06 & 68.50 & 60.61 & 33.20 \\
Sig.+ALF & +Router EMA$^\dagger$ & W8A8s & 45.25 & -1.94 & 28.39 & 29.95 & 53.11 & 42.04 & 52.09 & 66.59 & 56.85 & 33.00 \\
Sig.+ALF & Hada. & bf16 & 47.92 & --- & 36.25 & 29.95 & 55.93 & 43.06 & 52.96 & 68.55 & 62.23 & 34.40 \\
Sig.+ALF & Hada. & W8A8s & 45.88 & -2.04 & 30.60 & 28.50 & 54.59 & 42.70 & 51.85 & 66.54 & 59.05 & 33.20 \\
Sig.+ALF & Hada.+EMA$^\dagger$ & bf16 & 47.46 & --- & 35.47 & 29.44 & 53.45 & 42.93 & 53.99 & 67.68 & 61.31 & 35.40 \\
Sig.+ALF & Hada.+EMA$^\dagger$ & W8A8s & 45.67 & -1.79 & 28.12 & 30.72 & 54.25 & 41.45 & 51.62 & 65.61 & 57.98 & 35.60 \\
\midrule
Switch & Baseline & bf16 & 47.21 & --- & 35.30 & 29.18 & 55.51 & 41.96 & 52.96 & 67.30 & 60.28 & 35.20 \\
Switch & Baseline & W8A8s & 46.35 & -0.87 & 29.56 & 30.20 & 54.50 & 42.24 & 55.01 & 66.43 & 58.62 & 34.20 \\
Switch & +Router EMA & bf16 & 47.12 & --- & 35.67 & 29.52 & 53.66 & 42.43 & 52.25 & 67.85 & 61.01 & 34.60 \\
Switch & +Router EMA & W8A8s & 45.68 & -1.44 & 28.76 & 28.92 & 52.99 & 42.32 & 52.25 & 68.01 & 59.02 & 33.20 \\
Switch & Hada. & bf16 & 47.16 & --- & 36.21 & 29.01 & 53.70 & 42.49 & 53.35 & 67.95 & 61.53 & 33.00 \\
Switch & Hada. & W8A8s & 45.79 & -1.37 & 28.84 & 29.18 & 53.75 & 42.40 & 52.25 & 65.89 & 59.79 & 34.20 \\
Switch & Hada.+EMA & bf16 & 47.22 & --- & 36.08 & 28.50 & 53.58 & 42.62 & 53.04 & 68.01 & 60.37 & 35.60 \\
Switch & Hada.+EMA & W8A8s & 45.42 & -1.81 & 29.05 & 29.69 & 52.78 & 42.61 & 51.93 & 65.51 & 59.17 & 32.60 \\
\bottomrule
\end{tabular*}
\par\vspace{3pt}
\begin{minipage}{\textwidth}\scriptsize Uniform $\mathrm{SE}_8 = \pm 0.43\%$ across all rows; $^\dagger$zero-centered Sigmoid+ALF; Hada.\ = \hadasmooth{}.\end{minipage}
\end{table*}

\begin{table*}[t]
\centering
\caption{\textbf{Offline 15-arm 3B-A0.5B probes ($65{,}520$ tokens/arm; Hada.\ = \hadasmooth{}): (a) dominant residual channel, 5-mode PTQ $\Delta\text{CE}$, and exact fold checks; (b) RoPE attention common-mode gradient share, routing mutual information, and router PTQ flip rates.}
Exact offline folding holds router logit error $\le 5.68\times 10^{-14}$ and bf16 Hadamard KL $\le 6.09\times 10^{-5}$ across all arms.
Oracle Batch-Mean is unfoldable and suffers an evaluation-batch mismatch (bf16 $2.3648$ vs.\ $2.3380$ Baseline), while unrotated 3B routers retain a residual channel under standalone \hadasmooth{} (Switch Norm~T1 $9.78\% \to 3.53\%$ upon adding EMA).}
\label{tab:app_moe_probes}
\scriptsize
\renewcommand{\arraystretch}{0.92}
\setlength{\tabcolsep}{2.2pt}
\emph{(a) Dominant residual channel, basis split, 5-mode PTQ $+\Delta\text{CE}$ (nat); percentages omit \%; $^\dagger$zero-centered Sigmoid+ALF; exact fold checks}\par\vspace{1.5pt}
\begin{tabular*}{\textwidth}{@{\extracolsep{\fill}}llccccccccccccc@{}}
\toprule
Regime & Arm & Norm T1 & $\max|x|$ & $\gamma_{\min}$ & $\mu_{\text{res},1}$ & $\mu_{\text{head},1}$ & bf16 & Res-I8 & W8A8d & W8A8s & W8A4 & All-8/8 & Fold & KL \\
\midrule
No-Aux & Baseline & 17.90 & 262.98 & 0.4824 & 18.78 & 50.21 & 2.3380 & 0.0338 & 0.0546 & 0.0863 & 0.1120 & 0.0926 & $0$ & --- \\
No-Aux & +Bias & 18.00 & 263.97 & 0.5039 & 20.72 & 48.92 & 2.3394 & 0.0358 & 0.0590 & 0.0917 & 0.1186 & 0.1028 & $0$ & --- \\
No-Aux & +Router $H$ & 6.78 & 179.11 & 0.5508 & 8.03 & 47.58 & 2.3394 & 0.0084 & 0.0523 & 0.0711 & 0.0909 & 0.0659 & $2.66{\times} 10^{-15}$ & --- \\
No-Aux & Batch-Mean & 18.05 & 253.59 & 0.4844 & 18.99 & 48.62 & 2.3648 & 0.0283 & 0.0543 & 0.1027 & 0.1100 & 0.0882 & $0$ & --- \\
No-Aux & +Router EMA & 16.58 & 250.95 & 0.5078 & 18.54 & 48.24 & 2.3430 & 0.0303 & 0.0571 & 0.1075 & 0.1091 & 0.0995 & $5.33{\times} 10^{-15}$ & --- \\
\midrule
1-Shared+Top-7 & Base & 10.67 & 272.53 & 0.5820 & 16.47 & 46.75 & 2.3326 & 0.0183 & 0.0417 & 0.0832 & 0.1019 & 0.0659 & $0$ & --- \\
1-Shared+Top-7 & +Router EMA & 14.48 & 270.97 & 0.5273 & 16.04 & 46.78 & 2.3335 & 0.0146 & 0.0461 & 0.1096 & 0.1153 & 0.0648 & $7.11{\times} 10^{-15}$ & --- \\
\midrule
Switch & Baseline & 17.67 & 247.86 & 0.5352 & 21.89 & 48.61 & 2.3432 & 0.0259 & 0.0713 & 0.1244 & 0.1145 & 0.1184 & $0$ & --- \\
Switch & +Router EMA & 17.91 & 249.23 & 0.6719 & 27.53 & 36.84 & 2.3467 & 0.0245 & 0.0786 & 0.1363 & 0.1315 & 0.1163 & $5.33{\times} 10^{-15}$ & --- \\
Switch & Hada. & 9.78 & 198.44 & 0.2207 & 2.35 & 50.91 & 2.3406 & 0.0172 & 0.0666 & 0.1135 & 0.0752 & 0.0975 & $0$ & $5.090{\times} 10^{-5}$ \\
Switch & Hada.+EMA & 3.53 & 129.73 & 0.5469 & 2.58 & 34.76 & 2.3392 & 0.0081 & 0.0643 & 0.1212 & 0.0687 & 0.0800 & $7.11{\times} 10^{-15}$ & $5.034{\times} 10^{-5}$ \\
\midrule
Sig.+ALF & Baseline & 16.26 & 511.75 & 0.4121 & 15.19 & 52.07 & 2.3304 & 0.0521 & 0.0630 & 0.0859 & 0.0983 & 0.1445 & $0$ & --- \\
Sig.+ALF & +Router EMA$^\dagger$ & 2.33 & 687.78 & 0.9492 & 1.00 & 55.09 & 2.3462 & 0.0832 & 0.1840 & 0.1892 & 0.1216 & 0.4190 & $5.68{\times} 10^{-14}$ & --- \\
Sig.+ALF & Hada. & 5.48 & 264.00 & 0.2852 & 2.71 & 52.99 & 2.3313 & 0.0082 & 0.0613 & 0.0875 & 0.0645 & 0.0769 & $0$ & $5.012{\times} 10^{-5}$ \\
Sig.+ALF & Hada.+EMA$^\dagger$ & 0.61 & 213.64 & 0.8516 & 0.79 & 54.69 & 2.3474 & 0.0407 & 0.2116 & 0.2595 & 0.1187 & 0.4239 & $5.68{\times} 10^{-14}$ & $6.086{\times} 10^{-5}$ \\
\bottomrule
\end{tabular*}\par\vspace{3pt}
\emph{(b) RoPE attention common-mode gradient share ($\|G_{\text{cm}}\|_F^2/\|G\|_F^2$, \%), routing mutual information, load skew, and router PTQ flip rates (\%)}\par\vspace{1.5pt}
\begin{tabular*}{\textwidth}{@{\extracolsep{\fill}}llccccccccccc@{}}
\toprule
Regime & Arm & $W_Q$ & $W_K^{\text{RoPE}}$ & $W_V$ & $I(E;X)$ & NMI & MaxCov & $>$50/90 & Step CV & Head CV & INT8 Flip & FP8 Flip \\
\midrule
No-Aux & Baseline & 31.02 & 19.12 & 70.82 & 0.5110 & 12.29 & 65.92 & 1.75 / 0.44 & 0.5543 & 0.9693 & 0.53 & 1.11 \\
No-Aux & +Bias & 31.56 & 18.68 & 70.40 & 0.5113 & 12.29 & 64.10 & 1.38 / 0.44 & 0.5609 & 0.9666 & 0.55 & 1.09 \\
No-Aux & +Router $H$ & 30.88 & 19.12 & 70.56 & 0.5135 & 12.35 & 57.57 & 1.38 / 0.31 & 0.5286 & 0.9271 & 0.49 & 1.11 \\
No-Aux & Batch-Mean & 33.39 & 20.70 & 70.75 & 0.4908 & 11.80 & 30.85 & 0.38 / 0.00 & 0.1864 & 0.4808 & 0.53 & 1.21 \\
No-Aux & +Router EMA & 32.51 & 20.41 & 71.30 & 0.5259 & 12.64 & 35.13 & 0.31 / 0.00 & 0.2240 & 0.5305 & 0.65 & 1.43 \\
\midrule
1-Shared+Top-7 & Base & 34.98 & 21.99 & 73.20 & 0.6308 & 15.17 & 44.22 & 0.69 / 0.12 & 0.4708 & 0.8334 & 0.58 & 1.30 \\
1-Shared+Top-7 & +Router EMA & 36.22 & 23.03 & 75.76 & 0.6191 & 14.89 & 29.51 & 0.19 / 0.00 & 0.2011 & 0.5016 & 0.68 & 1.58 \\
\midrule
Switch & Baseline & 32.00 & 19.41 & 70.23 & 0.3827 & 9.20 & 14.65 & 0.00 / 0.00 & 0.1136 & 0.0699 & 0.78 & 1.76 \\
Switch & +Router EMA & 35.68 & 22.23 & 75.32 & 0.4340 & 10.43 & 15.29 & 0.00 / 0.00 & 0.1150 & 0.0858 & 0.80 & 1.78 \\
Switch & Hada. & 29.94 & 19.50 & 69.34 & 0.3872 & 9.31 & 14.52 & 0.00 / 0.00 & 0.1176 & 0.0688 & 0.76 & 1.76 \\
Switch & Hada.+EMA & 32.64 & 21.96 & 72.37 & 0.4209 & 10.12 & 15.05 & 0.00 / 0.00 & 0.1040 & 0.0856 & 0.78 & 1.78 \\
\midrule
Sig.+ALF & Baseline & 35.14 & 23.04 & 72.52 & 0.7659 & 18.42 & 14.73 & 0.00 / 0.00 & 0.1429 & 0.0745 & 0.66 & 1.40 \\
Sig.+ALF & +Router EMA$^\dagger$ & 68.55 & 52.23 & 96.97 & 0.2302 & 5.54 & 17.32 & 0.00 / 0.00 & 0.0834 & 0.1232 & 1.55 & 4.28 \\
Sig.+ALF & Hada. & 32.54 & 20.43 & 71.71 & 0.7800 & 18.75 & 14.92 & 0.00 / 0.00 & 0.1436 & 0.0736 & 0.57 & 1.37 \\
Sig.+ALF & Hada.+EMA$^\dagger$ & 66.86 & 49.65 & 97.13 & 0.2339 & 5.62 & 17.10 & 0.00 / 0.00 & 0.0875 & 0.1230 & 1.46 & 4.33 \\
\bottomrule
\end{tabular*}
\par\vspace{1.5pt}
\begin{minipage}{\textwidth}\scriptsize NMI (\%): $100\cdot I(E;X)/\log E$; MaxCov (\%): peak expert token coverage; $>$50/90: mean experts/layer above $50\%/90\%$ coverage ($\times 100/E$ for \%); Step/Head CV: soft-prob / hard-load CVs ($E\cdot\mathrm{SD}$); INT8/FP8 Flip (\%): top-$K$ flip rate.\end{minipage}
\end{table*}

\begin{table*}[t]
\centering
\caption{\textbf{FP64 attention backward common-mode gradient share probe across synthetic verification, 163M NoPE, 9B MLA, and 3B RoPE MHA on 16 disjoint validation sequences.}
All 648 per-layer 163M/9B entries and 720 3B projections satisfy the exact decomposition identity to $<10^{-14}$ with zero NaNs.
Pre-softmax attention-score projections are separated from downstream post-softmax value and shared-latent linear paths.
Unrotated keys $W_K$ NoPE and $W_{UK}$ cancel to numerical precision, while rotary keys $W_K^{\text{RoPE}}$ and $W_{KR}$, queries, values, and shared $W_{DKV}$ remain nonzero.}
\label{tab:app_attn_termA}
\scriptsize
\setlength{\tabcolsep}{2.2pt}
\begin{tabular*}{\textwidth}{@{\extracolsep{\fill}}llccc@{}}
\toprule
Model / Arm & Projection(s) & Common-Mode $\|G_{\text{cm}}\|_F^2/\|G\|_F^2$ & $\|\bar\delta\|_2/\mathrm{rms}(\delta)$ / Floor & Notes \\
\midrule
\multicolumn{5}{@{}l@{}}{\emph{Pre-softmax attention-score projections ($W_Q, W_K, W_{UQ}, W_{UK}, W_{KR}, W_{DQ}$)}} \\
Synthetic FP64 & MHA $W_K$ (NoPE) & $1.14 \times 10^{-30}$ & $1.27 \times 10^{-16}$ & Verified exact zero \\
Synthetic FP64 & MLA $W_{UK}$ & $1.24 \times 10^{-31}$ & $7.10 \times 10^{-17}$ & Verified exact zero \\
163M NoPE (Base) & $W_Q$ / $W_K$ (NoPE) & $17.62\%$ / $\mathbf{5.28\times 10^{-13}}$ & $W_K$: $7.41\times 10^{-9}$ & Max $W_K$: $3.68\times 10^{-12}$ \\
163M NoPE (Bias-0) & $W_Q$ / $W_K$ (NoPE) & $18.40\%$ / $\mathbf{3.40\times 10^{-13}}$ & $W_K$: $7.18\times 10^{-9}$ & Max $W_K$: $1.06\times 10^{-12}$ \\
9B MLA (Base) & $W_{UK}$ (NoPE) / $W_{KR}$ (RoPE) & $\mathbf{4.19\times 10^{-7}}$ / $11.46\%$ & bf16 floor / nonzero & $W_{DQ}$ $35.86\%$ \\
9B MLA (Base) & $W_{UQ}$ (nope / rope / full) & $57.16\%$ / $57.23\%$ / $57.30\%$ & nonzero & 24L mean, 16 seqs \\
9B MLA (\hadasmooth{}) & $W_{UK}$ (NoPE) / $W_{KR}$ (RoPE) & $\mathbf{4.35\times 10^{-7}}$ / $10.43\%$ & bf16 floor / nonzero & $W_{DQ}$ $33.06\%$ \\
9B MLA (\hadasmooth{}) & $W_{UQ}$ (nope / rope / full) & $57.46\%$ / $58.19\%$ / $57.99\%$ & nonzero & 24L mean, 16 seqs \\
9B MLA (Stop-Grad) & $W_{UK}$ (NoPE) / $W_{KR}$ (RoPE) & $\mathbf{5.09\times 10^{-7}}$ / $9.03\%$ & bf16 floor / nonzero & $W_{DQ}$ $34.90\%$ \\
9B MLA (Stop-Grad) & $W_{UQ}$ (nope / rope / full) & $56.54\%$ / $57.05\%$ / $57.00\%$ & nonzero & 24L mean, 16 seqs \\
3B RoPE MHA (13 arms) & $W_Q$ / $W_K^{\text{RoPE}}$ & $29.9$--$36.2\%$ / $18.7$--$23.0\%$ & nonzero & Non-collapsed range (Table~\ref{tab:app_moe_probes}b) \\
3B RoPE MHA (Sig.+EMA$^\dagger$) & $W_Q$ / $W_K^{\text{RoPE}}$ & $66.9$--$68.6\%$ / $49.7$--$52.2\%$ & nonzero (inflated) & $2.5\times$ trunk $\|\mu\|_2$ growth \\
\midrule
\multicolumn{5}{@{}l@{}}{\emph{Post-softmax value \& shared-latent linear paths (downstream of attention weights; not pre-softmax logit projections)}} \\
163M NoPE (Base / Bias-0) & $W_V$ & $50.45\%$ / $48.88\%$ & nonzero & Passes $\mu$ forward \\
9B MLA (Base / Hada. / Stop-Grad) & $W_{UV}$ & $32.30\%$ / $34.80\%$ / $38.01\%$ & nonzero & 24L mean, 16 seqs \\
9B MLA (Base / Hada. / Stop-Grad) & $W_{DKV}$ (shared K/V latent) & $64.36\%$ / $64.28\%$ / $63.17\%$ & nonzero & Shared latent path \\
3B RoPE MHA (13 non-collapsed arms) & $W_V$ & $69.3$--$75.8\%$ & nonzero & Non-collapsed range (Table~\ref{tab:app_moe_probes}b) \\
3B RoPE MHA (Sig.+EMA$^\dagger$) & $W_V$ & $97.0$--$97.1\%$ & nonzero (inflated) & $2.5\times$ trunk $\|\mu\|_2$ growth \\
\bottomrule
\end{tabular*}
\end{table*}

\clearpage
\twocolumn[\section{Architecture, Implementation, and Evaluation Details}\label{app:details}\vspace{4pt}]
\setlength{\parskip}{0.8pt plus 0pt minus 0.2pt}
\makeatletter
\renewcommand\paragraph{\@startsection{paragraph}{4}{\z@}{0.22ex \@plus 0.06ex \@minus 0.06ex}{-0.65em}{\normalsize\bf}}
\makeatother

\paragraph{Real-hardware CUTLASS INT8 latency benchmark.}
Table~\ref{tab:app_int8_latency} reports end-to-end 24-layer 9B MoE latency on an idle single GPU without native FP4 support using PyTorch 2.11 CUTLASS INT8 GEMMs, Triton 3.6.0 static quantizers, and \texttt{HadamardRotator} kernels.
Across decode $N \in \{1, 16, 64\}$ and prefill $N \in \{512, 2{,}048, 4{,}096\}$, folded \hadasmooth{} matches the unmodified INT8 graph with zero overhead.
Rotating the 47 MLP down-projections online adds $+1.7$--$4.5\%$ for $N \ge 16$, versus $+7.4$--$18.7\%$ and $+53.0\%$ at $N=1$ for 215 online rotations.

\paragraph{9B MoE pretraining setup.}
The 9B model has 24 layers with $d = 1{,}280$, 128 experts, top-8 routing, MLA, and 4-stream residuals of width $5{,}120$.
Layer~1 is dense; layers 2--24 use DeepSeek-style Sigmoid+ALF routing on AdamW, so \hadasmooth{} acts at the LM head without router centering.
It uses sandwich norms with post-branch scale $0.003$, one MTP head, untied embeddings, and a bias-free LM head with $V = 129{,}280$.
We train from scratch on 32~GPUs for $16{,}000$ steps totaling $134.2$B tokens with sequence length $4{,}096$, batch $2{,}048$, $2{,}000$-step warmup, constant peak LR through step~$10{,}000$, cosine decay to $16{,}000$, and gradient clip $1.0$.
Muon updates 2D trunk matrices at RMS $0.2$; AdamW updates embeddings, norms, routers, and the LM head with $\eta = 5.9 \times 10^{-4}$, $\lambda = 0.1$, and $\varepsilon = 10^{-8}$.
An independent unmonitored \hadasmooth{} run matches at 16k steps with final val $2.0695$, top-1 $0.00285$, and peak $|x| = 9.9$.

\paragraph{Evaluation protocol and orthogonal probe.}
Megatron logs periodic validation passes plus a final pass $0.0033$--$0.0034$~nat lower across 16k runs.
Table~\ref{tab:main_9b} lists final passes, Table~\ref{tab:app_9b_taps} reconciles both, and Figure~\ref{fig:overview_16k}a plots periodic deltas.
Probes evaluate 64 sequences totaling $261{,}899$ tokens with bootstrap $95\%$ CIs.
Evaluations use \texttt{lm-evaluation-harness} v0.4.13 with folded $W_{\text{deploy}} \leftarrow WH$ across eight tasks: LAMBADA with $5{,}153$, ARC-C with $1{,}172$, ARC-E with $2{,}376$, HellaSwag with $10{,}042$, WinoGrande with $1{,}267$, PIQA with $1{,}838$, BoolQ with $3{,}270$, and OpenBookQA with $500$.
The online monitor samples 8 of 16 micro-batches totaling $4.19$M tokens every 50 steps at $0.16\%$ overhead.
Random directions $v$ attenuate common-mode gradients by $|\mu^\top v|/\|\mu\|_2 \sim \mathcal{O}(d^{-1/2})$, or $84$--$130\times$ empirically.
Figure~\ref{fig:feedback_16k}b therefore tests orthogonal controls $v \perp u$ with $\max|u^\top v| \le 7.5 \times 10^{-9}$ on 16 disjoint validation sequences totaling $65{,}457$ tokens.

\begin{table}[!t]
\centering
\caption{\textbf{Single-GPU CUTLASS INT8 and Triton Hadamard 9B MoE latency (ms, $\Delta$ vs.\ Folded).}
25 warmup and 100 CUDA-event iterations on an idle GPU (24 layers, top-8 MoE, MLA SDPA, $2{,}048$-token cache, $129{,}280$-way head).
At $d{=}1{,}280$ and $N{=}32{,}768$, Triton $H_{20}\otimes H_{64}$ takes $133.3\;\mu\text{s}$ fwd ($1.22\times$ vs.\ $162.8\;\mu\text{s}$ dense $Q$) and $256.5\;\mu\text{s}$ fwd+bwd ($1.77\times$ vs.\ $454.8\;\mu\text{s}$).
At $N{=}4{,}096$, it takes $69.5\;\mu\text{s}$ fwd ($0.50\times$ vs.\ $34.9\;\mu\text{s}$ cuBLAS) and $167.9\;\mu\text{s}$ fwd+bwd ($0.57\times$ vs.\ $95.0\;\mu\text{s}$).
Lowest per row in \textbf{bold}.}
\label{tab:app_int8_latency}
\scriptsize
\renewcommand{\arraystretch}{0.80}
\setlength{\tabcolsep}{2.2pt}
\begin{tabular*}{\columnwidth}{@{\extracolsep{\fill}}lccc@{}}
\toprule
Tokens $N$ & \textbf{Folded (0 online $H$)} & MLP-Down $H$ (47) & Full Online $H$ (215) \\
\midrule
$1$ (Dec.) & \textbf{66.12} (\textbf{0.0\%}) & 72.59 (+9.8\%) & 101.13 (+53.0\%) \\
$16$ (Dec.) & \textbf{172.78} (\textbf{0.0\%}) & 180.61 (+4.5\%) & 205.16 (+18.7\%) \\
$64$ (Dec.) & \textbf{241.45} (\textbf{0.0\%}) & 249.37 (+3.3\%) & 275.59 (+14.1\%) \\
\midrule
$512$ (Pre.) & \textbf{331.63} (\textbf{0.0\%}) & 341.16 (+2.9\%) & 359.20 (+8.3\%) \\
$2{,}048$ (Pre.) & \textbf{381.60} (\textbf{0.0\%}) & 397.89 (+4.3\%) & 431.38 (+13.0\%) \\
$4{,}096$ (Pre.) & \textbf{450.08} (\textbf{0.0\%}) & 457.66 (+1.7\%) & 483.51 (+7.4\%) \\
\bottomrule
\end{tabular*}
\end{table}

\paragraph{Companion dense controls and code release.}
Untied 163M models use 12 GPT-2 layers with $d = 768$ and $V = 50{,}257$ on FineWeb for $4{,}000$ steps totaling $2.1$B tokens, with Muon $\eta = 2.12 \times 10^{-4}$ and AdamW $\eta = 6 \times 10^{-4}$.
Matched bias controls train on disjoint FineWeb-Edu shards.
\texttt{RowAdam} replaces per-entry moments $v_{j,k}$ with row means $v_j = \frac{1}{d}\sum_{k=1}^d g_{j,k}^2$ on the LM head to preserve $O(d)$ equivariance.
Tied 110M controls use 12 pre-RMSNorm layers with $d = 768$, $V = 32{,}000$, $E = W$, and $H_{768} = H_{12} \otimes H_{64}$ on FineWeb-Edu.
Megatron-LM code, Triton kernels, PTQ hooks, and PyTorch scripts: \repoNote{}

\paragraph{3B-A0.5B Standard MoE setup.}
We train 15 16-layer Pre-RMSNorm MoE runs with RoPE, SwiGLU, $d = 1{,}024$, $E = 64$, top-$K = 8$, and $d_{\text{ff}} = 896$.
Models use an untied LM head with $H_{1024} = H_2^{\otimes 10}$ and omit hyper-connections, sandwich norms, MLA, and MTP.
Each run uses DP$=8$, EP$=8$, sequence length $4{,}096$, global batch $256$, and $9{,}536$ steps totaling $10.0$B FineWeb-Edu tokens.
Regimes cover No-Aux Softmax with 5 arms, 1-Shared + Top-7 Softmax with 2 arms, Switch Softmax+Aux at $10^{-2}$ in a $2\times 2$ factorial, and Sigmoid+ALF with sequence auxiliary weight $10^{-4}$ in a $2\times 2$ factorial.
Muon updates 2D trunk weights; AdamW updates embeddings, norms, the LM head, and all 16 routers with $\eta = 6 \times 10^{-4}$, cosine decay to $6 \times 10^{-5}$, 400 warmup steps, $\beta_2 = 0.95$, and $\lambda = 0.1$.

\paragraph{Baseline hyperparameter provenance.}
All baselines use fixed literature defaults without sweeps.
Muon \citep{jordan2024muon,liu2025moonlight} uses spectral-scale v1 with matched AdamW-RMS scale $0.2$; AdamW \citep{loshchilov2019adamw} uses $\beta_2=0.95$, $\lambda=0.1$, and $\varepsilon=10^{-8}$.
Switch balancing \citep{fedus2022switch} sets auxiliary weight $10^{-2}$, and DeepSeek Sigmoid+ALF \citep{wang2024auxiliarylossfree,deepseek2024v3} applies post-sigmoid bias $b_{\text{dyn}}$ with sequence auxiliary weight $10^{-4}$.
\texttt{RowAdam} \citep{zhang2025adammini} pools row second moments; Sink-Free Attention \citep{xiao2024streamingllm} adds learnable $k,v$ biases.
SmoothQuant \citep{xiao2023smoothquant} migrates with $\alpha=0.5$ calibrated on 8 disjoint sequences totaling $32{,}768$ tokens and folds offline.
QuaRot-style Hadamard transforms \citep{ashkboos2024quarot,liu2025spinquant} apply Kronecker rotations to 47 MLP down-projection or 215 linear inputs.
Neither \hadasmooth{} nor router EMA introduces tuned hyperparameters.

\end{document}